\documentclass[10pt,twocolumn,letterpaper]{article}

\usepackage[pagenumbers]{cvpr} 

\usepackage{adjustbox}
\usepackage{booktabs}
\usepackage{multirow}
\usepackage{fontawesome5}
\usepackage[most]{tcolorbox}
\usepackage[table,dvipsnames]{xcolor}

\definecolor{venuebluegray}{RGB}{125,145,165}
\definecolor{BoxHeaderBg}{HTML}{6885A3}
\definecolor{BoxBodyBg}{HTML}{F2F4F7}
\definecolor{BoxBorder}{HTML}{6885A3}

\newtcolorbox{cvprobserve}[1]{
    enhanced,
    colback=BoxBodyBg,
    colframe=BoxBorder,
    colbacktitle=BoxHeaderBg,
    coltitle=white,
    fonttitle=\bfseries\itshape,
    title={#1},
    arc=3pt,
    boxrule=1pt,
    titlerule=0pt,
    left=8pt,
    right=8pt,
    top=6pt,
    bottom=6pt
}

\usepackage{microtype}
\usepackage{graphicx}
\usepackage{subcaption}
\usepackage{booktabs}
\usepackage{amsmath}
\usepackage{amssymb}
\usepackage{mathtools}
\usepackage{amsthm}

\theoremstyle{plain}

\theoremstyle{definition}

\definecolor{oursblue}{RGB}{235,244,255}
\definecolor{blue}{RGB}{35,105,190}
\definecolor{cvprblue}{rgb}{0.21,0.49,0.74}

\usepackage[
    pagebackref,
    breaklinks,
    colorlinks,
    allcolors=cvprblue
]{hyperref}

\usepackage{xr-hyper}

\usepackage[capitalize,noabbrev]{cleveref}

\def\confName{CVPR}
\def\confYear{2027}

\title{DCA$^{2}$: \underline{D}irection-\underline{C}orrected \underline{A}daptive \underline{Ca}che Reuse for Efficient Multimodal Diffusion Inference}

\author{%
\NoHyper
\begin{tabular}{c}
Morunliu Yang$^{1,3,*,\ddagger}$,\quad
Xiaoyang Weng$^{1,3,*,\ddagger}$,\quad
Yanyan Lu$^{1}$,\quad
Xuan Sun$^{2}$,\quad
Jin Tao$^{2}$,\\
Kaien Peng$^{1}$,\quad
Juntao Li$^{1,3,\dagger}$
\end{tabular}
\and
\begin{tabular}{c}
$^{1}$Soochow University \quad
$^{2}$Shiwen Zhiyu (Hangzhou) Network Technology Co., Ltd.\\
$^{3}$Meta-Stone (Pinghu) Co., Ltd.
\end{tabular}
\and
\begin{tabular}{c}
\texttt{\{mrlyangnlp, xyweng35\}@stu.suda.edu.cn}
\quad
\texttt{ljt@suda.edu.cn}
\end{tabular}
\endNoHyper
}

\begin{document}

\twocolumn[{
\renewcommand\twocolumn[1][]{#1}
\maketitle

\vspace{-3em}
\begin{center}
    \textbf{\texttt{\faGithub~Project Page: \textcolor{violet}{ \url{https://yangmrl-nlp.github.io/Direction-Corrected-Adaptive-Cache}}}}
\end{center}
\vspace{-0.5em}

\begin{center}
\centering
\vspace{-2mm}
\captionsetup{font={small}, skip=3pt}

\includegraphics[
    width=\linewidth,
    trim=68 33 50 40,
    clip
]{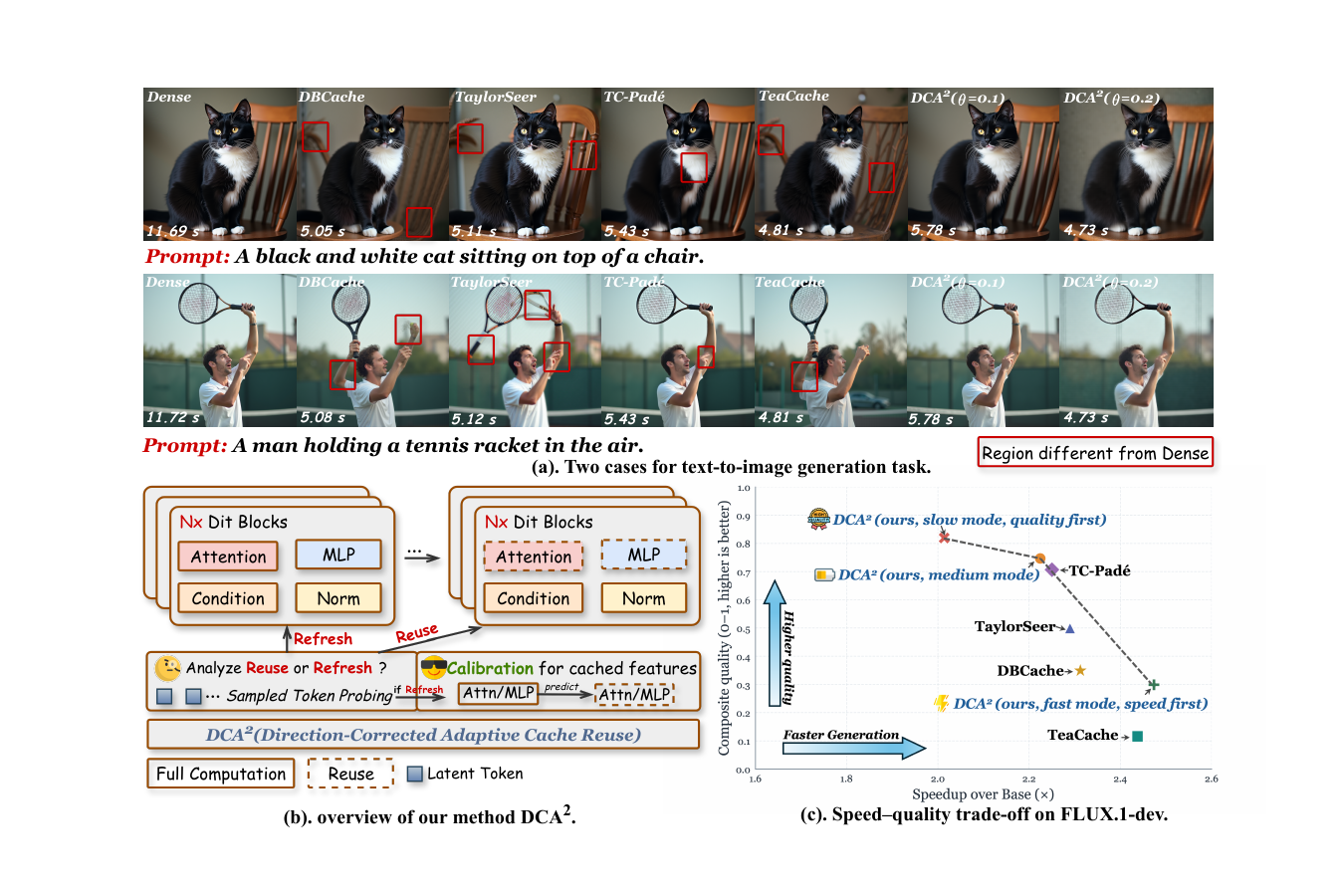}

\captionof{figure}{
    \textbf{Overview of DCA$^2$ and its effectiveness
    in accelerating Visual Diffusion Models.}
    \textbf{(a).} Qualitative comparisons on
    text-to-image generation, where DCA$^2$ achieves
    substantial inference speedups while maintaining
    visual fidelity to dense computation.
    \textbf{(b).} Overview of our method DCA$^2$,
    which adaptively decides whether to reuse cached
    features or perform full computation, using
    sampled token probing and direction-corrected
    feature calibration to mitigate accumulated errors.
    \textbf{(c).} Speed-quality trade-off on FLUX.1-dev.
    The joint quality score is the arithmetic mean
    of the min-max normalized ImageReward, CLIP,
    PSNR, SSIM, and direction-reversed LPIPS scores,
    demonstrating the effectiveness of DCA$^2$
    across different threshold settings.
}
\label{fig:overview}

\end{center}
}]

\begingroup
\renewcommand{\thefootnote}{\fnsymbol{footnote}}

\footnotetext[1]{Equal contribution.}

\footnotetext[2]{Corresponding author.}

\footnotetext[3]{This work was completed
when Morunliu Yang and Xiaoyang Weng interned at Meta-Stone (Pinghu) Co., Ltd.}

\endgroup

\setcounter{footnote}{0}

\begin{abstract}
Diffusion models have achieved impressive results in video and multimodal generation, but their iterative denoising process incurs substantial computational costs. Existing caching-based acceleration methods typically reuse intermediate features across adjacent timesteps based primarily on magnitude similarity, while overlooking the fact that residuals with similar magnitudes may exhibit substantially different directions. This can lead to trajectory drift and noticeable degradation in visual quality. Therefore, we propose \textbf{DCA$^2$} (\textbf{D}irection-\textbf{C}orrected \textbf{A}daptive \textbf{Ca}che Reuse), a training-free caching framework that performs fine-grained, direction-corrected feature reuse. DCA$^2$ dynamically determines whether a feature can be reused according to its temporal variation and an adaptive threshold. For feature reuse, we separate expensive feature computation from lightweight conditional modulation. General feature gating recomputes conditional modulation using current conditions, while full-cache error calibration corrects the feature content through ridge regression for subsequent reuse. Unlike directly reusing cached hidden states, our method preserves the computational benefits of caching while reducing the accumulated error caused by directional mismatch. We evaluate DCA$^2$ on text-to-video, text-to-image, and image editing  tasks using multiple diffusion models, including Wan2.1, MiniMax-H3 and FLUX.1-dev. Across different experimental setups, DCA$^2$ consistently reduces inference latency while maintaining competitive generation quality. 



\end{abstract}

\section{Introduction}
\label{sec:introduction}

Diffusion models~\citep{sohl2015deep} have become a widely used framework for visual generation, supporting image synthesis, video generation, and image editing. Models for these visual tasks are collectively termed Visual Diffusion Models (VDMs)~\citep{wangvdms}. They generate visual content through iterative denoising, in which a neural network progressively refines noisy representations under input conditions. Diffusion Transformers (DiTs) perform this computation through stacks of attention and feed-forward blocks, providing a common architectural foundation for image and video generation. Image models such as FLUX.1-dev~\citep{flux2024} model spatial dependencies to capture object structure and relationships within an image. Further, video models such as Wan, Open-Sora, and HunyuanVideo~\citep{wan2025wan,zheng2024open,kong2025hunyuanvideosystematicframeworklarge} model temporal dependencies to maintain coherent motion and consistent appearance across frames.

Despite these advances, VDMs incur substantial computational and memory costs during inference. In particular, the large number of visual tokens, the computational cost of spatiotemporal attention, and the repeated evaluation of neural networks across multiple denoising steps collectively impose considerable computational and memory demands.

\begin{figure}[t]
    \centering
    \includegraphics[width=1.0\linewidth,trim=20 13 25 10, clip]{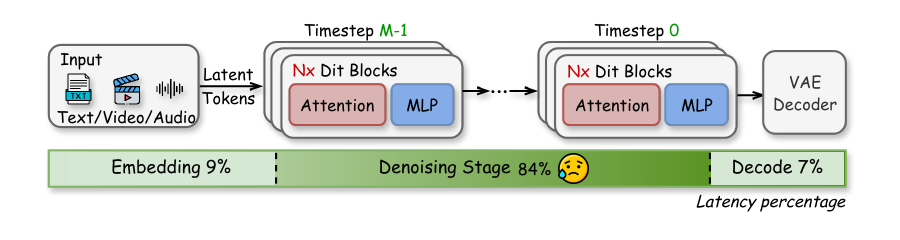}
    \caption{Overall inference process of VDMs and the latency percentage distribution of one inference case of Wan 2.1 model.}
    \label{fig:intro}
    \vspace{-10pt}
\end{figure}

As shown in Figure~\ref{fig:intro}, assuming that there are $M$ time steps and $N$ blocks, a complete inference requires $M \times N$ forward propagations. As illustrated by the latency distribution, these repeated forward propagations account for the majority of the total inference time, making the denoising process the primary computational bottleneck. These challenges become even more pronounced as video resolution, duration, and model scale continue to increase, resulting in substantial inference latency and limiting the practical deployment of VDMs in real-time and resource-constrained scenarios. 

\begin{figure*}[t]
    \centering
    \includegraphics[width=\linewidth]{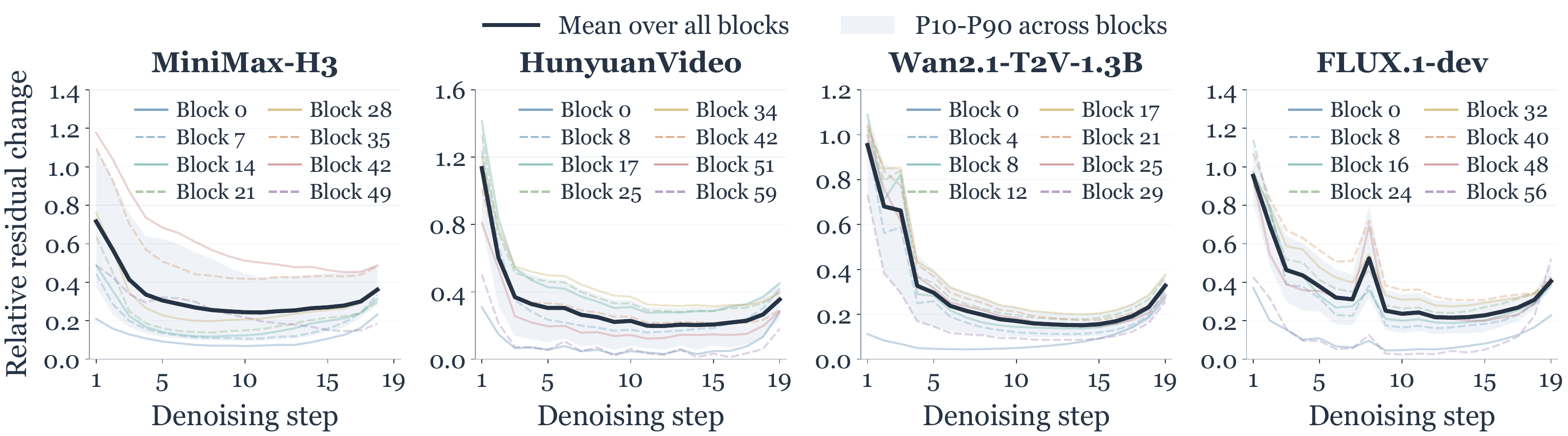}
    \caption{\textbf{Cross-step residual variation across four diffusion transformers.}
    We measure the relative residual change
    $\lVert R_t^{(l)}-R_{t-1}^{(l)}\rVert_1 /
     \lVert R_{t-1}^{(l)}\rVert_1$
    over all visual tokens and channels.
    Faint colored curves show eight representative blocks per model;
    the dark curve and shaded region indicate the mean and
    10\% to 90\% percentiles across all blocks, respectively.
    All models use the same scene prompt and a 20-step request.}
    \label{fig:relative_l1}
    \vspace{-10pt}
\end{figure*}

Consequently, inference acceleration for Visual Diffusion Models has become an increasingly important research direction, aiming to reduce the computational overhead and latency of iterative generation while preserving visual quality across image and video generation, as well as temporal consistency and motion fidelity for video outputs. Developing efficient acceleration techniques is therefore essential for translating the impressive generative capabilities of VDMs into scalable and interactive generation applications. 

In this work, we revisit caching-based acceleration from the perspective of block residual evolution. Our empirical analysis reveals that, although residuals at adjacent denoising timesteps are highly similar, \textbf{\textit{their temporal directions of change vary substantially across timesteps, blocks, and model states.}} Therefore, directly reusing historical residuals can introduce directional errors that accumulate throughout the denoising trajectory.

Motivated by this observation, we propose a fine-grained adaptive caching framework that evaluates cache reliability under the current model state and selectively reuses expensive intermediate features. The reused representations are further calibrated using lightweight current-state observations and historical residual directions, enabling aggressive acceleration while mitigating cache-induced trajectory drift.

Our contributions are summarized as follows:
\begin{itemize}[itemsep=2pt]
    \item \textbf{Directional mismatch observation.}
    We find that residuals from adjacent diffusion timesteps can have similar magnitudes but substantially different directions. Directly reusing such residuals therefore introduces trajectory drift and degrades generation quality.

    \item \textbf{Direction-Corrected Adaptive Caching Reuse.}
    We propose \textbf{DCA$^2$}, a training-free caching framework that adaptively decides whether to reuse residuals based on their temporal variation and corrects the directional mismatch using feature gating and ridge-regression calibration.

    \item \textbf{Comprehensive evaluation.}
    We evaluate DCA$^2$ on multiple Visual Diffusion Models and generation tasks, including text-to-video, text-to-image, and image editing. Experiments demonstrate consistent latency reductions while preserving visual quality and temporal consistency.
\end{itemize}
\section{Related Works}

\subsection{Visual Diffusion Models}

Diffusion models~\citep{sohl2015deep} generate data by learning to reverse a gradual noising process: starting from Gaussian noise, a network is applied iteratively to produce samples from the data distribution. Early formulations are grounded in stochastic differential equations and their probability-flow ODEs~\citep{song2020score}, while DDIM~\citep{song2020denoising} introduces deterministic sampling that admits high-order solvers such as DPM-Solver~\citep{lu2022dpm} and enables accurate generation in far fewer steps. Rectified flow and flow matching~\citep{liu2022flow} further simplify the transport by learning nearly straight noise-to-data trajectories, which allows accurate sampling with a small number of evaluations and has become the dominant formulation in recent large-scale generators. Architecturally, the field has shifted from U-Net backbones~\citep{ronneberger2015u} to Diffusion Transformers (DiTs)~\citep{peebles2023scalable}, whose scalability underpins modern text-to-image systems and, more recently, text-to-video generation. Representative open-source video models such as HunyuanVideo~\cite{kong2025hunyuanvideosystematicframeworklarge}, Wan~\cite{wan2025wan}, and MiniMax-H3~\citep{minimaxh3} synthesize temporally coherent video at high resolution, with H3 additionally generating synchronized audio. Despite these advances, every sample requires tens of sequential denoiser evaluations, each executing the full network over an increasingly long token sequence; this iterative inference cost is the central bottleneck for practical deployment and the target of a growing line of acceleration research. 


\subsection{Acceleration for Visual Diffusion Models}

Currently, existing acceleration techniques mainly reduce the computational cost of video diffusion models by simplifying attention computation, reusing intermediate features, or shortening the denoising trajectory.

Sparse attention reduces attention computation by restricting token interactions to selected spatial, temporal, or content-dependent patterns~\citep{xi2025sparse,zhang2025fast,zhang2025spargeattention}. Distillation and consistency-based approaches enable generation in fewer steps through additional training~\citep{salimans2022progressive,luo2023latentconsistency}.

Feature caching instead exploits redundancy across denoising steps without retraining, with two main strategies: direct reuse and predictive correction. Direct reuse methods retain cached features or residuals at different granularities in DiTs. FORA and PAB reuse attention or MLP outputs~\citep{selvaraju2024fora,zhao2025pab}, while $\Delta$-DiT and BlockDance reuse block-level features~\citep{chen2024deltadit,zhang2025blockdance}. ToCa and TokenCache enable finer-grained reuse by selectively updating token features~\citep{zou2025toca,lou2024tokencache}. TeaCache, AdaCache, and DBCache in Cache-DiT adapt reuse decisions using input or intermediate-feature variation~\citep{liu2025teacache,kahatapitiya2025adacache,cachedit2025}. Predictive correction methods additionally adjust cached features to account for their evolution across denoising steps. FasterCache uses differences between historical attention features to refine reuse~\citep{lv2025fastercache}; TaylorSeer, HiCache, and TC-Pad\'e predict feature evolution using Taylor expansions, Hermite polynomials, and rational approximations, respectively~\citep{liu2025taylorseer,feng2025hicache,cui2026tcpade}. DiCache combines shallow-layer probing with dynamic alignment of historical cache trajectories~\citep{bu2025dicache}. Our method combines current-state probing and conditional modulation with refresh-time error calibration to improve the reliability of feature reuse.

\section{Method}
\label{sec:method}

\subsection{Preliminaries}
\label{sec:preliminaries}

\begin{cvprobserve}{Observation 1: Cross-Step Residual Similarity}
The residual features across adjacent diffusion steps exhibit high cosine similarity, indicating significant redundant computations.
\end{cvprobserve}

A block residual represents the net update that a DiT block applies to its input hidden states. At denoising step $s$, let $h_s^\ell$ and $h_s^{\ell,\mathrm{out}}$ denote the input and output of block $\ell$. Its residual on generation tokens is
\begin{equation}
    R_s^\ell = h_s^{\ell,\mathrm{out}} - h_s^\ell.
    \label{eq:block-residual}
\end{equation}
To examine residual similarity across denoising steps, we index the $T$ actual steps by $s=0,\ldots,T-1$ and measure the relative change in the same block's residual between consecutive steps as
\begin{equation}
    \rho_s^\ell =
        \frac{
        \lVert R_s^\ell - R_{s-1}^\ell\rVert_1
        }{
        \lVert R_{s-1}^\ell \rVert_1
        },
    \qquad \Delta R_s^\ell = R_s^\ell - R_{s-1}^\ell.
    \label{eq:residual-relative-change}
\end{equation}
The norms aggregate over all visual tokens and channels. A smaller $\rho_s^\ell$ indicates a smaller difference between consecutive residuals relative to the previous residual's scale. Figure~\ref{fig:relative_l1} compares this metric across MiniMax-H3, HunyuanVideo, Wan2.1-T2V-1.3B, and FLUX.1-dev. Across these models, the relative change in adjacent-step residuals is larger during the early and late denoising stages and remains lower and relatively stable in the middle, despite local fluctuations.


\begin{cvprobserve}{Observation 2: Residual Similarity vs.\  Stability}
Adjacent residuals are closely aligned, but their directions of change remain highly unpredictable.
\end{cvprobserve}

\begin{figure}[!hbtp]
  \centering
  \includegraphics[
  width=0.85\linewidth,
  trim=5 5 0 13,
  clip
]{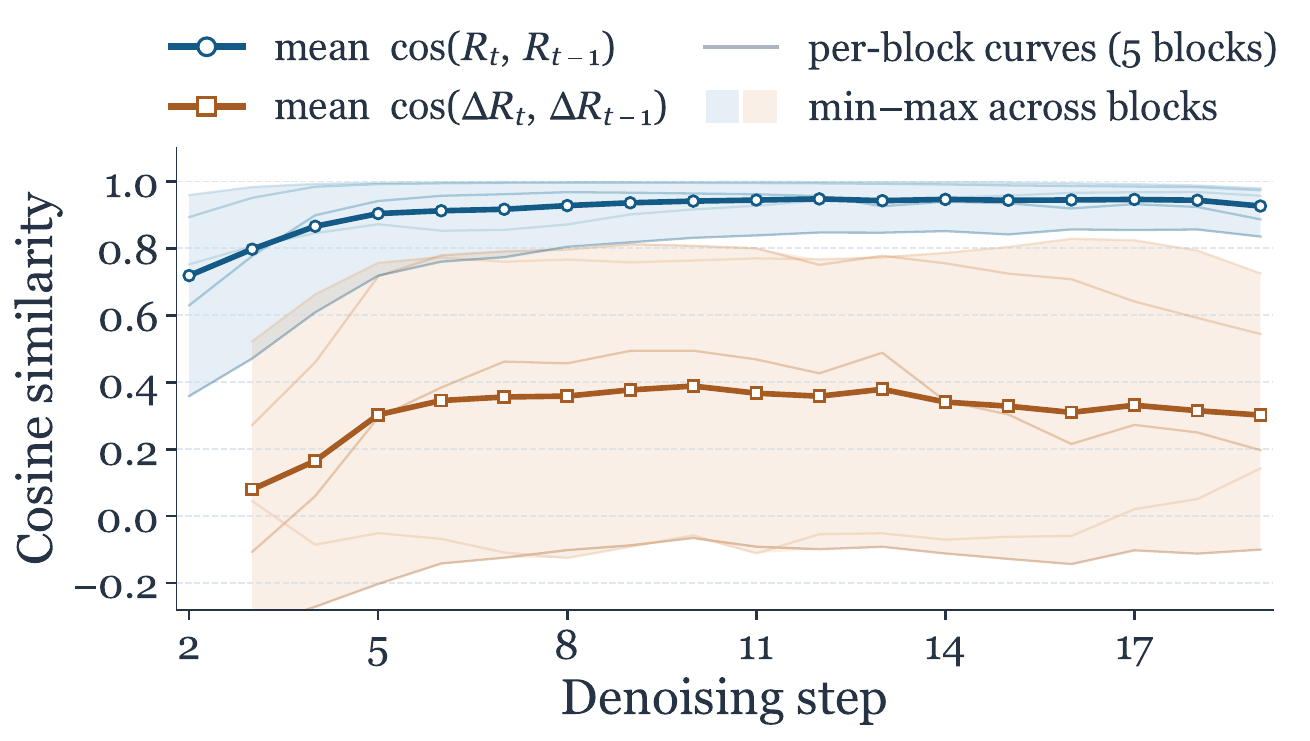}
  \caption{\textbf{Similar residuals, unstable change directions.} Per-step $\cos(\Delta R_s,\Delta R_{s-1})$ and $\cos(R_s, R_{s-1})$ across five MiniMax-H3 blocks. Thin curves show individual blocks, thick curves their means, and shading the min-max range.}
  \label{fig:residual_direction}
\end{figure}

Using MiniMax-H3 model as an example, we compare the cosine similarity of adjacent residuals with that of their increments in Figure~\ref{fig:residual_direction}. Across five sampled blocks, $\cos(R_s,R_{s-1})$ lies in $[0.76,0.99]$, whereas $\cos(\Delta R_s,\Delta R_{s-1})$ averages only $0.32$ and becomes negative in deeper blocks; block indices are omitted for clarity. These results suggest that high similarity between adjacent residuals does not imply consistent directions of change. This motivates checking cached residuals against current-step observations when deciding whether to reuse them. Additional results are provided in Appendix~\ref{app:residual-direction}.



\begin{cvprobserve}{Observation 3: Trajectory Drift \& Recovery}
Intermediate full computations limit trajectory drift and improve dynamics without resetting accumulated latent errors.
\end{cvprobserve}

\begin{figure}[t]
  \centering
  \includegraphics[
  width=\linewidth
]{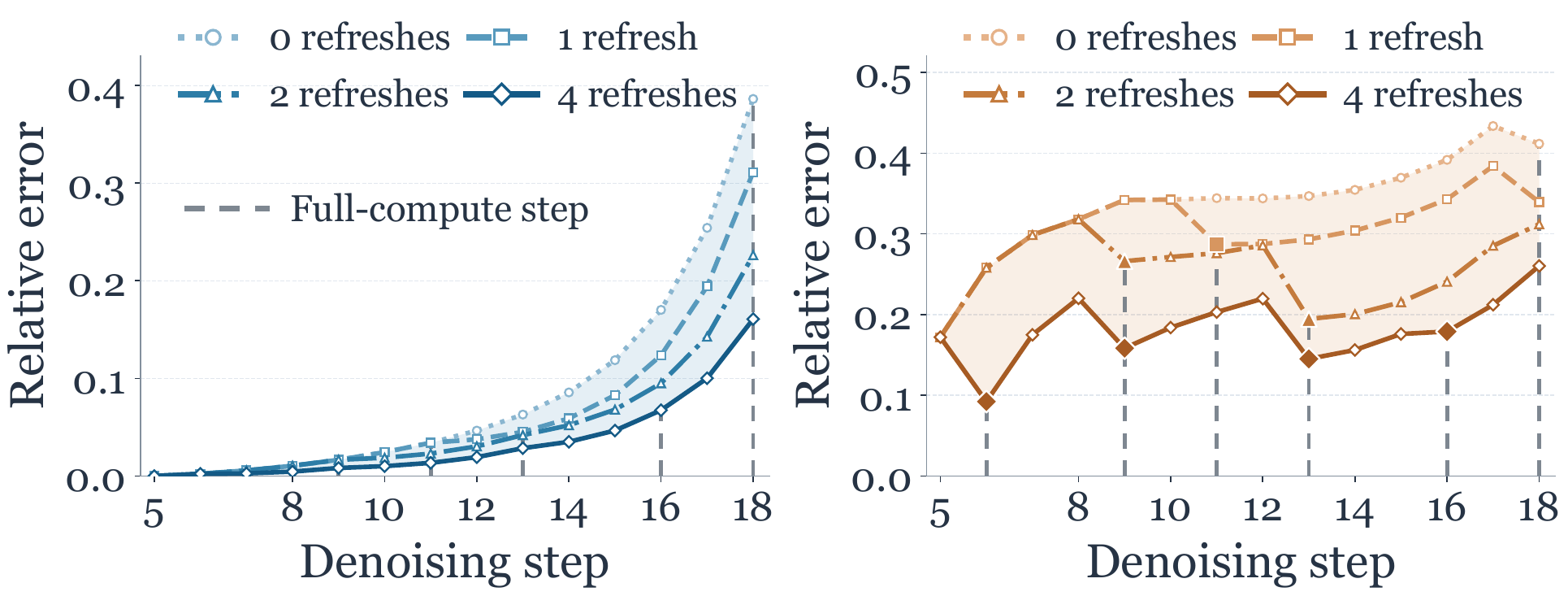}
  \caption{Relative latent drift \textbf{(left)} and velocity deviation \textbf{(right)} from a
    full-computation reference on MiniMax-H3. Dashed lines mark full evaluations
    across settings; filled markers indicate extra refreshes. Shading shows
    the gap between zero and four extra refreshes.One, two, and four extra
  refreshes reduce latent drift at the last denoiser input by $19.4\%$,
  $41.4\%$, and $58.4\%$, respectively.}
  \label{fig:trajfix}
  \vspace{-10pt}
\end{figure}

Local reuse errors can accumulate along the denoising trajectory. Under matched sampling conditions, let $x_s,v_s$ denote the input latent and predicted velocity of a full-computation reference, and $\widehat x_s,\widehat v_s$ their counterparts on a cached trajectory. We quantify latent drift and velocity deviation as
\begin{equation}
    d^{\mathrm{lat}}_s = \frac{\|\widehat x_s - x_s\|_2}{\|x_s\|_2},
    \qquad
    d^{\mathrm{vel}}_s = \frac{\|\widehat v_s - v_s\|_2}{\|v_s\|_2},
    \label{eq:trajectory-deviation}
\end{equation}
with all norms evaluated on the same fixed sample of visual tokens.
Figure~\ref{fig:trajfix} shows that intermediate full evaluations
can limit subsequent trajectory drift. On this MiniMax-H3 example,
one, two, and four extra refreshes reduce latent error at the last
denoiser input by $19.4\%$, $41.4\%$, and $58.4\%$, respectively,
relative to no extra refreshes. Velocity deviation often drops at
refresh steps, while the accumulated latent error remains nonzero.
Refreshes therefore improve subsequent dynamics without resetting the
current state to the reference trajectory. Additional results are provided in Appendix~\ref{app:trajectory-refresh}.

\begin{figure*}[t]
  \centering
  \includegraphics[width=\linewidth, trim=10 25 10 13, clip]
  {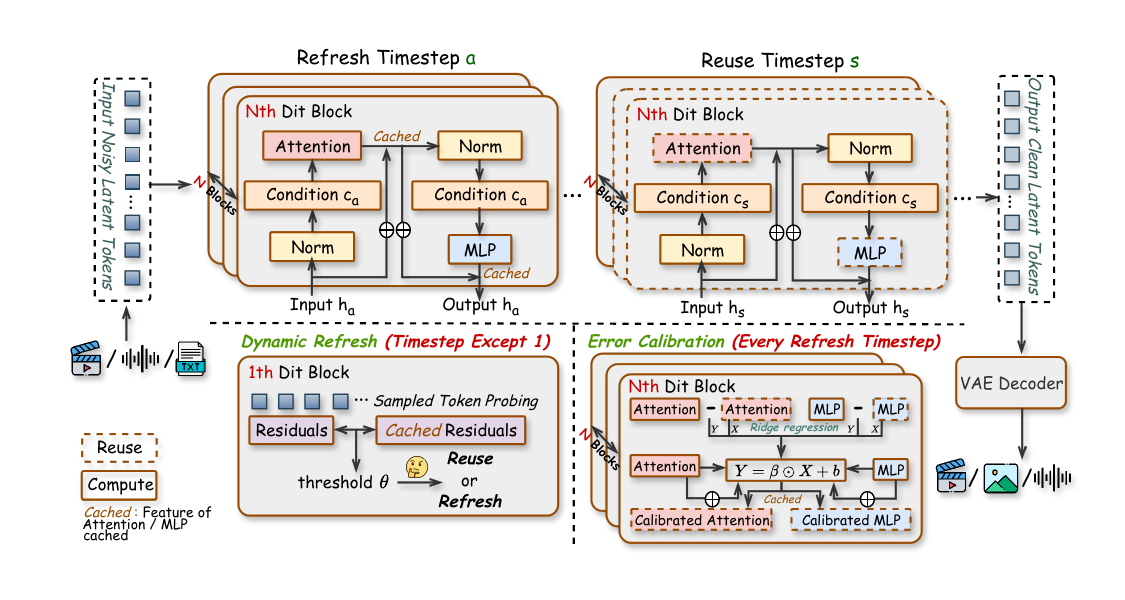}
  \caption{Overview of our \textbf{main method}. The first block is fully evaluated, and 64 randomly sampled tokens are used to determine whether the reuse criterion is satisfied. When reuse is enabled, subsequent blocks reuse cached expensive features(e.g. Attention, MLP) while retaining current conditional modulation and residual operations.}
  \label{fig:method}
\end{figure*}

\subsection{Overview}
\label{sec:overview}

We propose \textbf{DCA$^2$} (\textbf{D}irection-\textbf{C}orrected \textbf{A}daptive \textbf{Ca}che Reuse), a caching framework for diffusion transformers that couples temporal feature reuse with observation-driven updates. As illustrated in Figure~\ref{fig:method}, the framework integrates three complementary components: \textbf{dynamic refresh} determines when to recompute, \textbf{general feature gating} preserves current conditional modulation during reuse, and \textbf{full-cache error calibration} uses newly evaluated features to adjust the cache for subsequent steps.

Let $a<s$ denote the latest full refresh before the current step $s$. For a given expensive operation, $U_s$ denotes its native output on the current accelerated trajectory at step $s$, while $C_a$ denotes the tensor stored at refresh $a$ for reuse. Without calibration, $C_a=U_a$; otherwise, the stored copy may be adjusted. We omit block and cache-location indices for clarity.

\subsection{Dynamic Refresh}
\label{sec:dynamic-refresh}


To guide cache refresh decisions, we compare the first block’s current residual update with an update reconstructed from cached features. Specifically, we fully evaluate this block at every denoising step and sum its residual-branch updates to obtain the current probing signal $r_s$. We construct $\widehat r_s$ using features cached at the latest refresh and the current gates (Section~\ref{sec:feature-gating}). Both signals are evaluated at the same sampled token positions, which remain fixed across denoising steps. The sampling budget is examined in our \hyperref[par:sampled-token-probing-study]{Sampled Token Probing Study}.

We quantify the discrepancy between the current and reconstructed residuals as
\begin{equation}
E_s=\frac{\operatorname{RMS}(r_s-\widehat r_s)}
{\max\!\left(\operatorname{RMS}(r_s),10^{-8}\right)}.
\label{eq:current-cache-defect}
\end{equation}
The normalized RMS error captures both magnitude and directional discrepancies relative to the current residual scale. 


To account for the denoising stage, we introduce the noise coefficient $\sigma_s$, which decreases during denoising. For flow matching with linear interpolation paths, an instantaneous velocity error induces a clean-state estimation error proportional to $\sigma_s$. Motivated by this relation, we define the refresh score as
\begin{equation}
S_s=\sigma_s E_s.
\label{eq:dynamic-refresh}
\end{equation}
This score serves as an empirical guide to refresh decisions. The derivation and native time conventions are provided in Appendix~\ref{app:refresh}.

When $S_s\geq\theta$ for a predefined threshold $\theta$, the remaining blocks are fully evaluated and their caches are refreshed. Otherwise, the features are reused within a fixed interval of interior blocks. The first-block observation anchor is updated alongside the interior caches, ensuring that both share the same refresh age; its features remain uncalibrated. Mandatory full steps and backend-specific thresholds are specified in Appendices~\ref{app:execution} and~\ref{app:backends}.



\definecolor{oursblue}{RGB}{235,244,255}
\definecolor{blue}{RGB}{35,105,190}


\definecolor{oursblue}{RGB}{235,244,255}
\definecolor{blue}{RGB}{35,105,190}

\begin{table*}[t]
\centering
\caption{Quantitative comparison for \textbf{text-to-video} generation. We report available full-set results on VBench-2.0 (3,209 videos per model), using 20 requested sampling steps. \textbf{Bold} denotes the best performances, and \underline{underline} denotes the second-best performances.}
\label{tab:text-to-video}

\begin{adjustbox}{max width=\textwidth}
\begin{tabular}{@{}llcccccc@{}}
\toprule
\multirow{2}{*}{Model} &
\multirow{2}{*}{Method} &
\multicolumn{2}{c}{Efficiency} &
\multicolumn{4}{c}{Visual Quality} \\
\cmidrule(lr){3-4}
\cmidrule(lr){5-8}
& &
Latency (s)$\downarrow$ &
FLOPs (T)$\downarrow$ &
VBench-2.0$\uparrow$ &
PSNR$\uparrow$ &
SSIM$\uparrow$ &
LPIPS$\downarrow$ \\
\midrule

\multirow{8}{*}{Wan2.1-T2V-1.3B}

& Base (20 steps)
& 100.70 (1.00$\times$)
& 3568.83 (1.00$\times$)
& 56.67\%
& --
& --
& --
\\

& TeaCache ($\tau=0.4$)
& \textbf{40.06 (2.51$\times$)}
& \textbf{1253.02 (2.85$\times$)}
& 50.64\%
& 15.56
& 0.5925
& 0.4728
\\


& TaylorSeer ($N=2$, $O=1$)
& 57.36 (1.76$\times$)
& 1839.60 (1.94$\times$)
& 50.83\%
& 15.39
& 0.5809
& 0.4417
\\



& TC-Padé ($\tau=1.0$)
& 45.77 (2.20$\times$)
& 1457.15 (2.45$\times$)
& 48.53\%
& 22.44
& 0.7267
& 0.2610
\\

& DBCache ($F_n=2$, $\tau=0.2$)
& 48.41 (2.08$\times$) & 1593.84 (2.24$\times$) & 49.29\% & 17.45 & 0.6441 & 0.3842
\\

\rowcolor{oursblue}
& DCA$^2$ (Ours, $\theta=0.1$)
& 54.17 (1.86$\times$)
& 1736.95 (2.05$\times$)
& \textbf{53.94\%}
& \textbf{24.38}
& \textbf{0.8208}
& \textbf{0.1622}
\\

\rowcolor{oursblue}
& DCA$^2$ (Ours, $\theta=0.2$)
& \underline{45.58 (2.21$\times$)}
& \underline{1403.62 (2.54$\times$)}
& \underline{51.12\%}
& \underline{22.51}
& \underline{0.7617}
& \underline{0.2608}
\\

\midrule

\multirow{7}{*}{MiniMax-H3}

& Base (20 steps)
& 133.04 (1.00$\times$) & 9211.30 (1.00$\times$) & 64.16\% & -- & -- & --
\\

& TeaCache ($\tau=0.4$)
& 72.60 (1.83$\times$) & 4741.06 (1.94$\times$) & 62.04\% & 17.30 & 0.6053 & 0.3364
\\

& TaylorSeer ($N=3$, $O=1$)
& 84.62 (1.57$\times$) & 5683.37 (1.62$\times$) & 61.48\% & 16.70 & 0.5841 & 0.3613
\\



& TC-Padé ($\tau=1.0$)
& \underline{70.77 (1.88$\times$)} & 4822.67 (1.91$\times$) & 62.11\% & 21.67 & \underline{0.7354} & 0.1921
\\

& DBCache ($F_n=2$, $\tau=0.08$)
& 71.50 (1.86$\times$) & \underline{4515.34 (2.04$\times$)} & 61.97\% & 17.44 & 0.6092 & 0.3315
\\

\rowcolor{oursblue}
& DCA$^2$ (Ours, $\theta=0.1$)
& 95.50 (1.39$\times$)
& 6018.67 (1.53$\times$)
& \textbf{63.60\%}
& \textbf{24.78}
& \textbf{0.8167}
& \textbf{0.1287}
\\

\rowcolor{oursblue}
& DCA$^2$ (Ours, $\theta=0.2$)
& \textbf{68.67 (1.94$\times$)}
& \textbf{4091.66 (2.25$\times$)}
& \underline{62.51\%}
& \underline{21.85}
& 0.7288
& \underline{0.1834}
\\

\bottomrule
\end{tabular}
\end{adjustbox}

\end{table*}

\definecolor{oursblue}{RGB}{235,244,255}
\definecolor{blue}{RGB}{35,105,190}

\begin{table*}[t]
\centering
\caption{Text-to-image generation on COCO 2017 val (5,000 images) using FLUX.1-dev with 20 sampling steps. \textbf{Bold} denotes the best performances, and \underline{underline} denotes the second-best performances.}
\label{tab:text-to-image-coco}
\label{tab:text-to-image}
\small
\setlength{\tabcolsep}{4pt}
\renewcommand{\arraystretch}{1.12}
\begin{adjustbox}{max width=\textwidth}
\begin{tabular}{@{}llccccccc@{}}
\toprule
\multirow{2}{*}{Model} & \multirow{2}{*}{Method} &
\multicolumn{2}{c}{Efficiency} & \multicolumn{2}{c}{Image Quality} & \multicolumn{3}{c}{Fidelity} \\
\cmidrule(lr){3-4} \cmidrule(lr){5-6} \cmidrule(lr){7-9}
& & Latency (s)$\downarrow$ & FLOPs (T)$\downarrow$ & ImageReward$\uparrow$ & CLIP$\uparrow$ & PSNR (dB)$\uparrow$ & SSIM$\uparrow$ & LPIPS$\downarrow$ \\
\midrule
\multirow{7}{*}{FLUX.1-dev}
& Base (20 steps)
& 11.70 (1.00$\times$) & 1487.80 (1.00$\times$) & 1.0438 & 26.11 & -- & -- & -- \\
& TeaCache ($\tau=0.6$)
& \underline{4.80 (2.44$\times$)} & \underline{593.63 (2.51$\times$)} & 0.9498 & 26.10 & 19.13 & 0.7416 & 0.3403 \\
& TaylorSeer ($N=3$, $O=1$)
& 5.11 (2.29$\times$) & 595.12 (2.50$\times$) & \textbf{1.0417} & 26.24 & 20.18 & 0.7734 & 0.2542 \\
& TC-Padé ($\tau=1.0$)
& 5.20 (2.25$\times$) & 642.61 (2.32$\times$) & 0.8876 & \textbf{26.36} & \underline{24.73} & \underline{0.8275} & \underline{0.2317} \\
& DBCache ($F_n=2, \tau=0.2$)
& 5.06 (2.31$\times$) & 626.44 (2.38$\times$) & 0.9628 & 26.17 & 20.74 & 0.7776 & 0.2943 \\
\rowcolor{oursblue}
& DCA$^2$ (Ours, $\theta=0.1$)
& 5.81 (2.01$\times$) & 703.09 (2.12$\times$) & \underline{1.0085} & 26.17 & \textbf{24.82} & \textbf{0.8597} & \textbf{0.1597} \\
\rowcolor{oursblue}
& DCA$^2$ (Ours, $\theta=0.2$)
& \textbf{4.73 (2.47$\times$)} & \textbf{554.69 (2.68$\times$)} & 0.8495 & \underline{26.32} & 22.02 & 0.7581 & 0.3513 \\
\bottomrule
\end{tabular}
\end{adjustbox}
\end{table*}


\begin{table*}[t]
\centering
\caption{Image editing results on GEditBench using Qwen-Image-Edit. SC, PQ, and OS are evaluated with the official VIEScore protocol; OS is the geometric mean of SC and PQ. \textbf{Bold} denotes the best performances, and \underline{underline} denotes the second-best performances.}
\label{tab:geditbench-qwen-edit}
\small
\setlength{\tabcolsep}{4pt}
\renewcommand{\arraystretch}{1.12}

\begin{adjustbox}{max width=\textwidth}
\begin{tabular}{@{}llcc|ccc|ccc@{}}
\toprule
\multirow{2}{*}{Model}
& \multirow{2}{*}{Method}
& \multicolumn{2}{c|}{Efficiency}
& \multicolumn{3}{c|}{GEdit-CN}
& \multicolumn{3}{c}{GEdit-EN} \\
\cmidrule(lr){3-4}
\cmidrule(lr){5-7}
\cmidrule(lr){8-10}
& & Latency (s)$\downarrow$
& FLOPs (T)$\downarrow$
& SC$\uparrow$ & PQ$\uparrow$ & OS$\uparrow$
& SC$\uparrow$ & PQ$\uparrow$ & OS$\uparrow$ \\
\midrule

\multirow{7}{*}{Qwen-Image-Edit}
& Dense (20 steps)
& 63.48 (1.00$\times$) & 7984.96 (1.00$\times$)
& 7.827 & 7.583 & 7.490
& 7.849 & 7.557 & 7.458 \\

& TeaCache ($\tau=0.35$)
& 29.35 (2.16$\times$) & 3623.87 (2.20$\times$)
& \textbf{7.878} & \underline{7.597} & \textbf{7.521}
& \textbf{7.998} & \textbf{7.561} & \textbf{7.563} \\

& TaylorSeer ($N=3, O=1$)
& 32.23 (1.97$\times$) & 3992.48 (2.00$\times$)
& 7.787 & \textbf{7.599} & 7.459
& 7.816 & \underline{7.552} & 7.450 \\

& TC-Pad\'e ($\tau=0.69$)
& \textbf{27.29 (2.33$\times$)} & \underline{3348.49 (2.38$\times$)}
& 6.711 & 5.596 & 5.879
& 6.878 & 5.560 & 5.945 \\

& DBCache ($F_n=2, \tau=0.65$)
& 30.28 (2.10$\times$) & 3740.55 (2.13$\times$)
& 7.565 & 6.775 & 6.951
& 7.648 & 6.788 & 6.980 \\

\rowcolor{oursblue}
& DCA$^2$ (Ours, Slow, $\theta=0.1$)
& 36.22 (1.75$\times$) & 4381.11 (1.82$\times$)
& \underline{7.806} & 7.574 & \underline{7.464}
& \underline{7.887} & 7.550 & \underline{7.500} \\

\rowcolor{oursblue}
& DCA$^2$ (Ours, Fast, $\theta=0.2$)
& \underline{28.12 (2.26$\times$)} & \textbf{3322.48 (2.40$\times$)}
& 7.786 & 7.437 & 7.380
& 7.813 & 7.468 & 7.401 \\

\bottomrule
\end{tabular}
\end{adjustbox}
\end{table*}

\subsection{General Feature Gating}
\label{sec:feature-gating}

The similarity in Figure~\ref{fig:relative_l1} motivates feature reuse, while Figure~\ref{fig:residual_direction} shows that similar residuals can have substantially different directions of change. Direct residual reuse also introduces bias from stale conditional modulation. We therefore apply current conditional gates to cached expensive features, a process we term feature gating. These gates are represented by the \textit{Condition} modules in Figure~\ref{fig:method}. For a block with current input $h_s$ and conditioning $c_s$ (time, text, and other native conditions), let $\mathbf U_s$ collect the selected expensive outputs and $\mathbf C_a$ their cached counterparts. Full evaluation and reuse are expressed as
\begin{equation}
h_s^{\mathrm{out}}=\mathcal S(h_s,c_s;\mathbf U_s), \qquad
\widehat h_s^{\mathrm{out}}=\mathcal S(h_s,c_s;\mathbf C_a),
\label{eq:feature-gating-overview}
\end{equation}
where $\mathcal S$ comprises the retained conditional modulation, residual additions, and stream operations. During a scheduled full evaluation, we record each block's native operators and their input and output tensors. We then trace dependencies backward from the block outputs to identify reusable expensive results using shared operator-type and tensor-size criteria (Appendix~\ref{app:expensive-operations}). Since the decomposition follows each block's native computation, the same procedure accommodates different attention branches, residual connections, and single- or multi-stream layouts without hand-crafted gating rules for each architecture. On reuse steps, $\mathcal S$ reevaluates these native gates and the other retained operations with current inputs and conditioning. Conditional dependencies within cached features remain historical, motivating the calibration in Section~\ref{sec:cache-calibration}.
\subsection{Full-Cache Error Calibration}
\label{sec:cache-calibration}

The reduction in velocity deviation and trajectory drift after full computes in Figure~\ref{fig:trajfix} motivates the use of freshly computed features to estimate cache error and guide corrections for subsequent reuse. At a full refresh $s$, native evaluation produces $U_s$, while the cache still contains the stored $C_a$ from the preceding refresh $a$. Their discrepancy provides a direct observation of the error in the stored feature at the current state, which we use to calibrate the cache for subsequent reuse.

\paragraph{Estimating cache error.}
We model the observed error $U_s-C_a$ as a channel-wise affine function of the stored feature. Using $C_a$ accounts for any earlier calibration and therefore targets the error of the tensor actually reused:
\begin{equation}
\underbrace{U_s-C_a}_{\text{observed cache error}}
\;\approx\;
\underbrace{\beta\odot C_a+b}_{\text{fitted error}}.
\label{eq:calibration-target}
\end{equation}
Flattening the non-channel dimensions yields paired feature and error observations for each channel. Ridge regression estimates one slope in $\beta$ and one offset in $b$ per channel, shared across all rows. Here, $\odot$ denotes elementwise multiplication with channel parameters broadcast across rows. The slope captures feature-dependent variation in the error, while the offset accounts for a shared additive bias. Distinct coefficients across channels allow the correction to adjust both feature magnitude and direction; regularization stabilizes the estimates when feature variation is small. All rows of each cached tensor contribute to the fit, including conditioning streams when present. The objective and closed-form solution are given in Appendix~\ref{app:calibration}.

\paragraph{Calibrating subsequent reuse.}
The fitted relation describes the error associated with $C_a$, whereas the next reuse interval starts from the newly computed feature $U_s$. We therefore evaluate the same affine relation at $U_s$ as a local extrapolation of the error in subsequent reuse, and store
\begin{equation}
C_s=U_s+\eta\left(\beta\odot U_s+b\right).
\label{eq:calibrated-cache}
\end{equation}
The coefficient $\eta$ controls the strength of the correction. Calibration is performed only at full refreshes and modifies the stored features without changing the current block output. Execution details and costs are provided in Appendix~\ref{app:execution}.


\section{Experiments}
\label{sec:experiments}

\subsection{Experimental Setup}

\paragraph{Models and Baselines.}
We conduct all experiments on Wan2.1-T2V-1.3B~\citep{wan2025wan}, MiniMax-H3~\citep{minimaxh3}, HunyuanVideo~\citep{kong2025hunyuanvideosystematicframeworklarge}, FLUX.1-dev~\citep{flux2024} and Qwen-Image-Edit~\citep{wu2025qwenimagetechnicalreport}. We compare our method with four baselines. \textbf{1). TeaCache}~\citep{liu2025teacache} estimates changes in DiT features from timestep to timestep and skips redundant denoising computations when the estimated change is sufficiently small. \textbf{2). TaylorSeer}~\citep{liu2025taylorseer} uses a Taylor expansion of previously computed model outputs to predict intermediate-step features, reducing the number of full model evaluations. \textbf{3). TC-Padé}~\citep{cui2026tcpade} uses a Padé approximation to predict skipped-step model outputs from cached evaluations along the denoising trajectory. \textbf{4). DBCache (Cache-DiT)}~\citep{cachedit2025} is the Dual Block Cache algorithm in the Cache-DiT framework. It computes a small set of front and back Transformer blocks to estimate the residual change and refine the cached hidden states, while reusing the intermediate block computations when the residual difference is below a predefined threshold.

\paragraph{Benchmarks and Metrics.}

The evaluation is conducted across three tasks: \textbf{text-to-image Generation}, \textbf{text-to-video Generation}, and \textbf{image editing}. For \textbf{text-to-image Generation}, we evaluate our method and baselines on the COCO 2017 validation set (5,000 images)~\citep{lin2014microsoft} and DrawBench~\citep{saharia2022photorealistic}. We employ ImageReward~\citep{xu2023imagereward} to assess human preference, CLIP Score~\citep{hessel2021clipscore} to measure text-image alignment, and PSNR, SSIM, and LPIPS to quantify fidelity. For \textbf{text-to-video Generation}, we evaluate our method and baselines on VBench-2.0~\citep{zheng2025vbench}, using 3,209 generated videos per model. We assess overall visual quality using the VBench-2.0 score and measure fidelity to the corresponding full-step baseline outputs using PSNR, SSIM, and LPIPS. For \textbf{image editing}, we evaluate our method and baselines on GEdit-Bench~\citep{liu2025step1xedit}, which covers a diverse range of editing types and prompts.

\paragraph{Implementation Details.}
All experiments are conducted on NVIDIA RTX 6000D GPUs. We evaluate our method with two threshold settings, $\theta \in \{0.1, 0.2\}$, corresponding to the slow and fast modes, respectively. Unless otherwise specified, the calibration strength is fixed to $\eta=0.75$, which is selected based on the calibration-strength ablation study in \cref{ablation}. For ridge regression, we use a regularization coefficient of $\kappa=0.3$.
 
\subsection{Main Results}
For text-to-video generation, as shown in Table~\ref{tab:text-to-video}, DCA$^2$ achieves the highest VBench-2.0 scores on Wan2.1-T2V-1.3B and MiniMax-H3 under the conservative setting ($\theta=0.1$), while also attaining the best PSNR, SSIM, and LPIPS. It delivers speedups of 1.86$\times$ and 1.39$\times$, respectively, reducing FLOPs by 51.3\% and 34.7\%. With $\theta=0.2$, speedups further increase to 2.21$\times$ and 1.94$\times$, offering a more aggressive efficiency-quality trade-off. Additional results on HunyuanVideo are provided in Appendix~\ref{app:hunyuan-t2v}.

For text-to-image generation, DCA$^2$ achieves the best fidelity on FLUX.1-dev across 5,000 COCO 2017 val images, attaining 24.82 dB PSNR, 0.8597 SSIM, and 0.1597 LPIPS with a 2.01$\times$ speedup and 52.7\% fewer FLOPs at $\theta=0.1$. At $\theta=0.2$, it achieves a 2.47$\times$ speedup and reduces FLOPs by 62.7\%. We further evaluate DCA$^2$ on Qwen-Image-Edit for the image editing task. As shown in Table~\ref{tab:geditbench-qwen-edit}, DCA$^2$ achieves the lowest FLOPs at $\theta=0.2$, while maintaining excellent generation quality and delivering a 1.75$\times$ speedup at $\theta=0.1$. Overall, these results demonstrate that DCA$^2$ consistently balances generation fidelity and computational efficiency across video generation, image generation, and image editing tasks. Additional results on DrawBench are provided in Appendix~\ref{app:drawbench}.

\subsection{Ablation Studies}
\label{ablation}

\begin{figure}[t]
  \centering
  \includegraphics[
  width=\linewidth,
  trim=5 10 0 13,
  clip
]{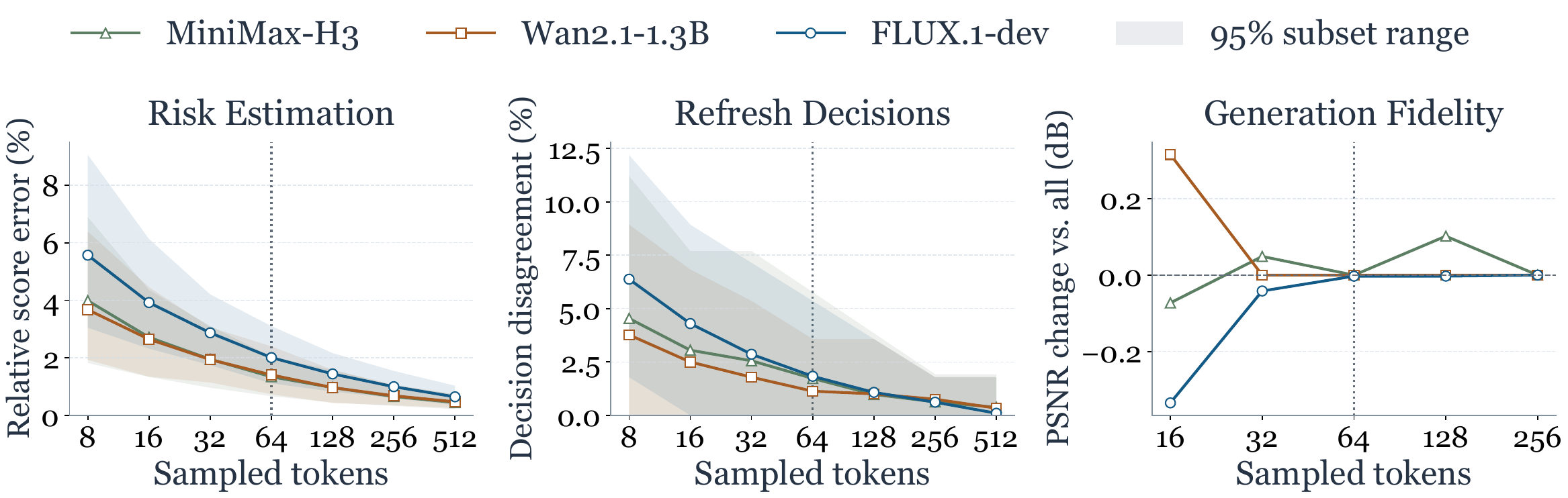}
  \caption{Relative score error (left) and refresh-decision disagreement (middle) against all-token observations; PSNR difference from the all-token controller (right), measured against a common dense reference. The first two panels exclude forced refreshes; shading shows the central 95\% range over 128 random subsets. Vertical dotted lines mark 64 tokens.}
  \label{fig:token-profile-sensitivity}
  \vspace{-10pt}
\end{figure}

\paragraph{Sampled Token Probing Study.}
\label{par:sampled-token-probing-study}
Dynamic refresh relies on reconstruction error and residual energies averaged over tokens. Uniform sampling approximates these statistics, and small estimation errors leave refresh decisions unchanged when the score is sufficiently far from the threshold. We evaluate sampling budgets on MiniMax-H3, Wan2.1-T2V-1.3B, and FLUX.1-dev, using four development cases per model and fixing all other settings. To balance probing cost and estimation accuracy, we adopt a 64-token budget for residual reconstruction and aggregation. As shown in Figure~\ref{fig:token-profile-sensitivity}, this budget yields a mean relative score error of 1.34\%--2.01\% and 98.17\%--98.87\% agreement with all-token refresh decisions.

\paragraph{Ablation Study on Threshold $\theta$.}
We study the effect of the cache-reuse threshold $\theta$ on MiniMax-H3 using VBench-2. A larger threshold permits longer reuse intervals and therefore reduces the number of full block evaluations. We report PSNR, SSIM, and LPIPS relative to the matched dense outputs, together with the resulting end-to-end speedup.
\begin{figure}[t]
    \centering
    \includegraphics[width=\linewidth]{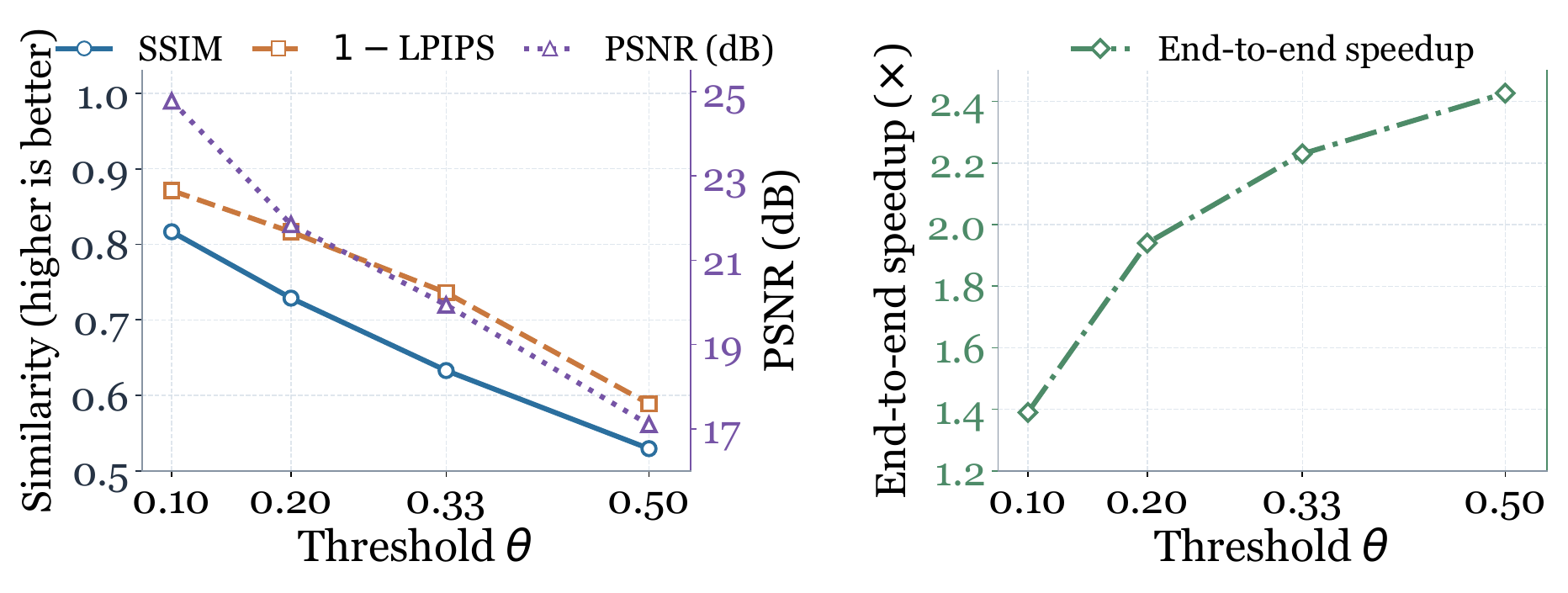}
    \caption{\textbf{Threshold ablation on MiniMax-H3.}
    A larger $\theta$ provides higher speedup but introduces greater
    deviation from the matched dense outputs.}
    \label{fig:h3-threshold-ablation}
    \vspace{-10pt}
\end{figure}
As shown in Fig.~\ref{fig:h3-threshold-ablation}, increasing $\theta$
produces a clear efficiency-fidelity trade-off. With
$\theta=0.10$, our method preserves relatively high fidelity while achieving a $1.39\times$ speedup. Increasing the threshold to $0.20$ improves the speedup to $1.94\times$, with a moderate reduction in similarity. At $\theta=0.33$, the method reaches a $2.23\times$ speedup, whereas the more aggressive setting $\theta=0.50$ achieves $2.42\times$ speedup at the cost of a more pronounced quality degradation. These results show that $\theta$ provides an effective control knob for adapting DCA$^2$ to different quality and latency requirements.
\begin{figure}[!hbtp]
    \centering
    \includegraphics[width=\linewidth, trim=5 15 10 15, clip]{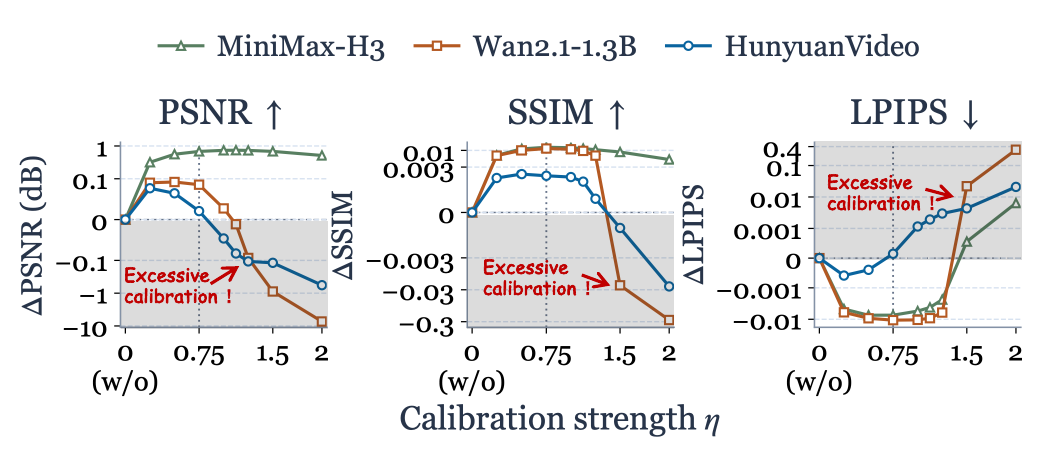}
    \caption{\textbf{Effect of calibration strength.}
    Changes in PSNR, SSIM, and LPIPS relative to $\eta=0$ (w/o calibration). Higher PSNR/SSIM and lower LPIPS changes indicate better fidelity.}
    \label{fig:error-calibration-eta}
    \vspace{-10pt}
\end{figure}
\paragraph{Effectiveness of Error Calibration.}
\label{sec:para:eec}
To isolate the effect of error calibration from cache scheduling, we sweep nine strengths over $0\leq\eta\leq2$ on MiniMax-H3, Wan2.1-T2V-1.3B, and HunyuanVideo. The $\eta=0$ setting retains cache reuse but disables correction (\emph{w/o calibration}); positive $\eta$ controls the magnitude of the affine correction in Eq.~\eqref{eq:calibrated-cache}. Figure~\ref{fig:error-calibration-eta} shows that moderate calibration improves fidelity, while excessive correction can degrade quality. Considering PSNR, SSIM, and LPIPS jointly across the three models, we choose $\eta=0.75$ as the default calibration strength and use it consistently across all models. More details are provided in Appendix~\ref{app:calibration-search}.


\section{Conclusion}
\label{sec:conclusion}

In this work, we propose DCA$^2$ (Direction-Correctd Adaptive Cache Reuse), a fine-grained cache-reuse framework for diffusion models that corrects the directional error of reused residuals through lightweight online calibration. Rather than directly reusing cached features, DCA$^2$ adaptively determines whether a residual can be reused and applies ridge-based error calibration when refreshing the cache. Experiments also demonstrate that DCA$^2$ achieves a favorable quality-efficiency trade-off, providing substantial inference acceleration while preserving generation fidelity across diverse visual tasks.
\section{LLM Usage Statement}

We used large language models to assist with English language polishing
and the drafting of selected portions of the manuscript. The research
ideas, method design, experimental design, analysis of results, and
figure creation were carried out by the authors. All AI-assisted text
was reviewed and revised by the authors, who take full responsibility
for the accuracy, originality, and integrity of the final manuscript.
\section{Acknowledgments}

This work was supported by the National Natural Science Foundation of China (NSFC No.  62622608 and 62576232).

{
    \small
    \bibliographystyle{ieeenat_fullname}
    \bibliography{main}
}



\clearpage
\appendix


\twocolumn[
    \begin{center}
        {\Large\bfseries
        DCA$^{2}$: \underline{D}irection-\underline{C}orrected
        \underline{A}daptive \underline{Ca}che Reuse for
        Efficient Multimodal Diffusion Inference
        \\[0.5em]
        Supplementary Materials
        \par}
    \end{center}
    \vspace{0.5em}
]

\vspace{0.5em}


\setcounter{figure}{0}
\setcounter{table}{0}
\setcounter{equation}{0}

\renewcommand{\thefigure}{S\arabic{figure}}
\renewcommand{\thetable}{S\arabic{table}}
\renewcommand{\theequation}{S\arabic{equation}}

\renewcommand{\theHfigure}{supp.\arabic{figure}}
\renewcommand{\theHtable}{supp.\arabic{table}}
\renewcommand{\theHequation}{supp.\arabic{equation}}


\section{Additional Preliminary Results}
\label{app:additional-results}

We supplement the MiniMax-H3 observations in
Section~\href{sec:preliminaries} with single-case diagnostics on
Wan2.1-T2V-1.3B and FLUX.1-dev.
Both models execute $20$ native denoising steps with the same prompt. Within each model,
all runs share the prompt, seed, and native sampling configuration.
We examine residual alignment and trajectory drift under full evaluations.

\subsection{Residual Similarity and Change-Direction Alignment}
\label{app:residual-direction}

Following the residual definitions in Eqs.~\eqref{eq:block-residual} and~\eqref{eq:residual-relative-change}, we measure $\cos(R_s^\ell,R_{s-1}^\ell)$ and $\cos(\Delta R_s^\ell,\Delta R_{s-1}^\ell)$ along each full-computation trajectory. Wan uses the conditional branch; FLUX uses the image stream.

\begin{figure}[t]
  \centering
  \begin{subfigure}[t]{0.485\linewidth}
    \centering
    \includegraphics[width=\linewidth]{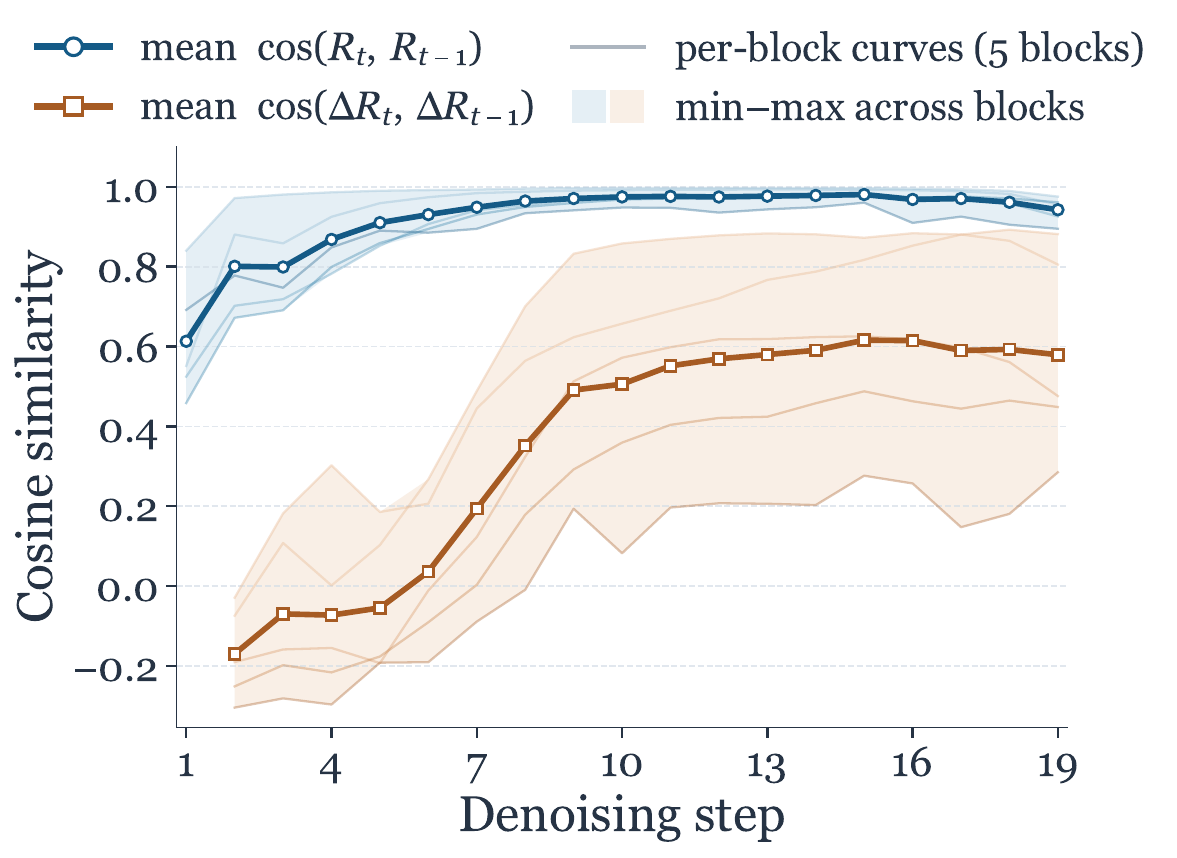}
    \caption{Wan2.1-T2V-1.3B}
    \label{fig:app-residual-direction-wan}
  \end{subfigure}\hfill
  \begin{subfigure}[t]{0.485\linewidth}
    \centering
    \includegraphics[width=\linewidth]{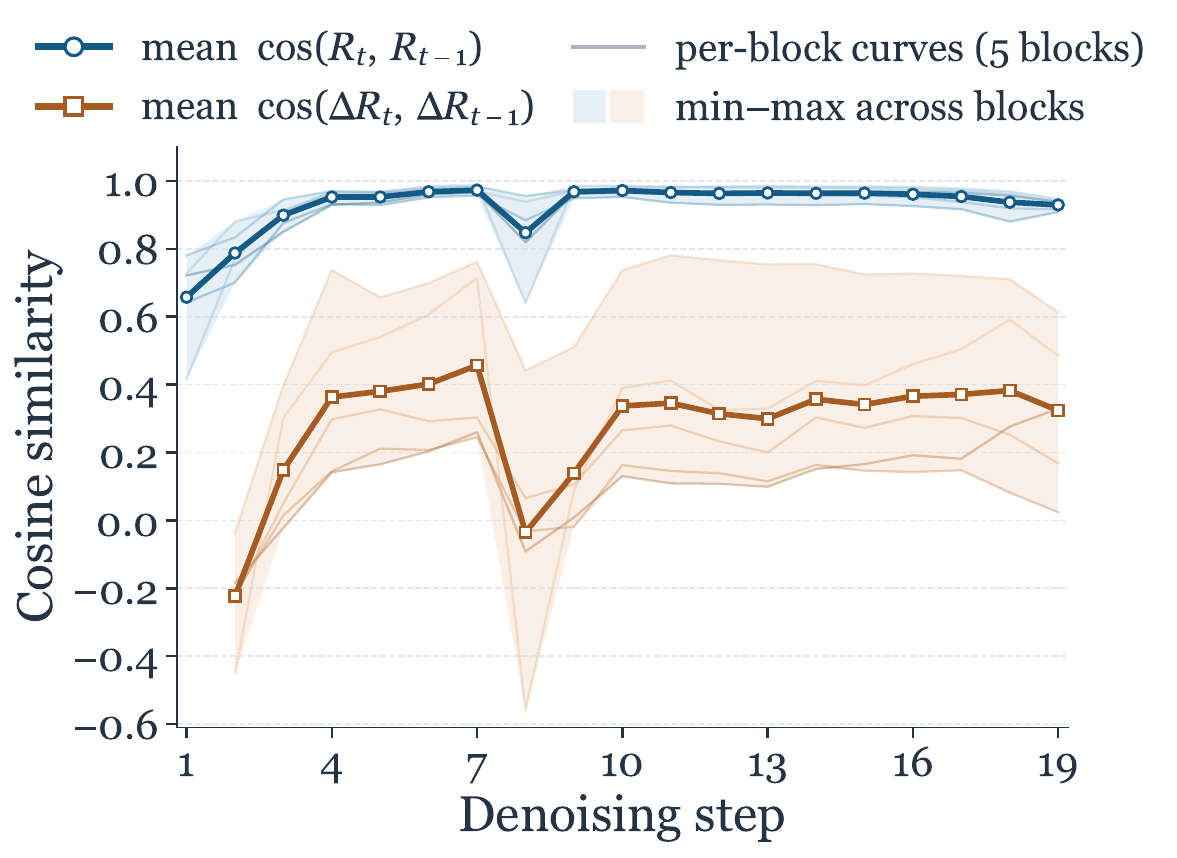}
    \caption{FLUX.1-dev}
    \label{fig:app-residual-direction-flux}
  \end{subfigure}
  \caption{\textbf{Residual similarity and change-direction alignment.}
    Thin curves show five blocks; thick curves and shading indicate
    their mean and min--max range. The legend index $t$ denotes the
    denoising step $s$ used in the text.}
  \label{fig:app-residual-direction}
\end{figure}

As shown in Figure~\ref{fig:app-residual-direction}, we observe higher alignment between adjacent residuals than between their increments. Averaged over blocks and all valid step pairs, residual cosine similarity is $0.922$ for Wan and $0.925$ for FLUX, whereas increment cosine similarity is $0.361$ and $0.282$, respectively. Increment alignment improves later in Wan but remains below residual alignment; both models also exhibit negative increment cosines at some early steps. Thus, closely aligned residuals can coexist with substantial changes in their update directions. This observation motivates assessing historical feature reuse against current observations.

\subsection{Trajectory Drift and Intermediate Refreshes}
\label{app:trajectory-refresh}

To isolate the effect of refresh timing, we reuse native branch features with current conditional gates in all interior blocks, with dynamic refresh and error calibration disabled. We add zero, one, two, or four intermediate refreshes at $\varnothing$, $\{11\}$, $\{9,13\}$, or $\{6,9,13,16\}$, respectively, using zero-based step indices.

We measure $d_s^{\mathrm{lat}}$ and $d_s^{\mathrm{vel}}$ from Eq.~\eqref{eq:trajectory-deviation} before each sampler update, using
the same fixed subset of visual tokens across all runs. The velocity is the actual sampler input, including guidance combination for Wan.
The full-computation reference is used only for offline evaluation.

\begin{figure*}[t]
  \centering
  \begin{subfigure}[t]{0.485\textwidth}
    \centering
    \includegraphics[width=\linewidth]{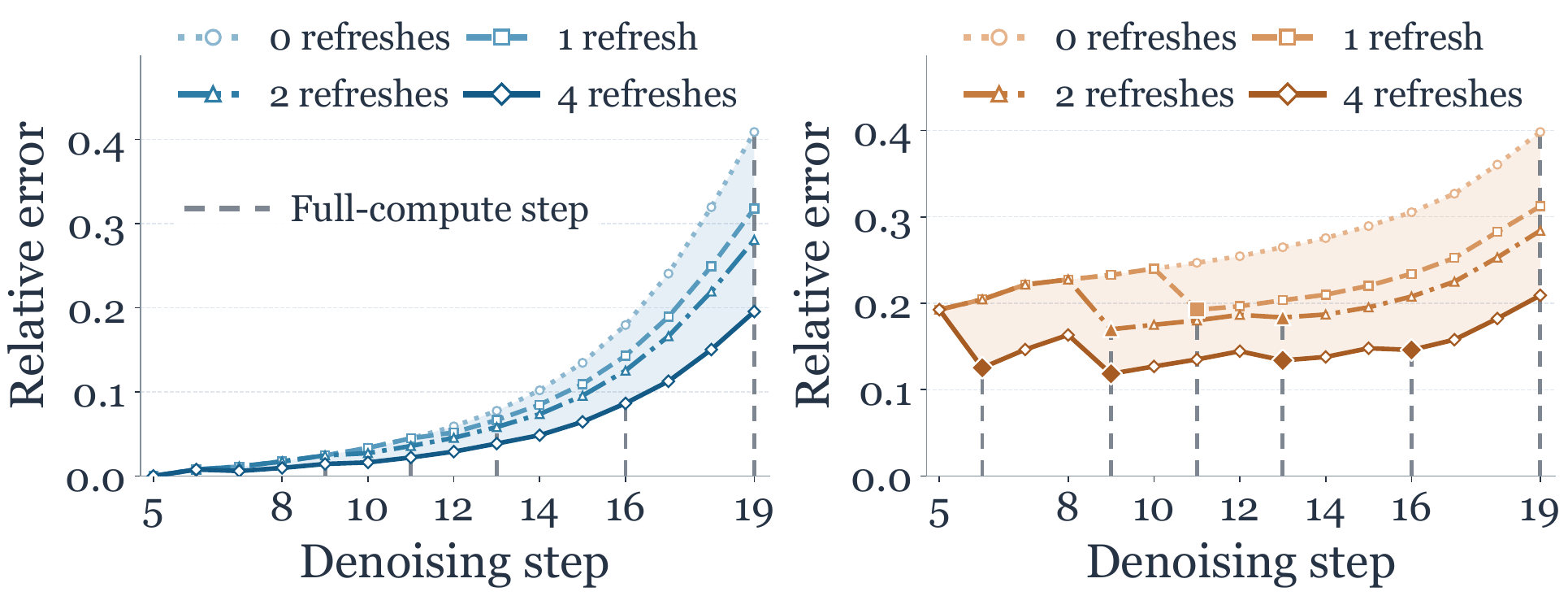}
    \caption{Wan2.1-T2V-1.3B}
    \label{fig:app-trajectory-refresh-wan}
  \end{subfigure}\hfill
  \begin{subfigure}[t]{0.485\textwidth}
    \centering
    \includegraphics[width=\linewidth]{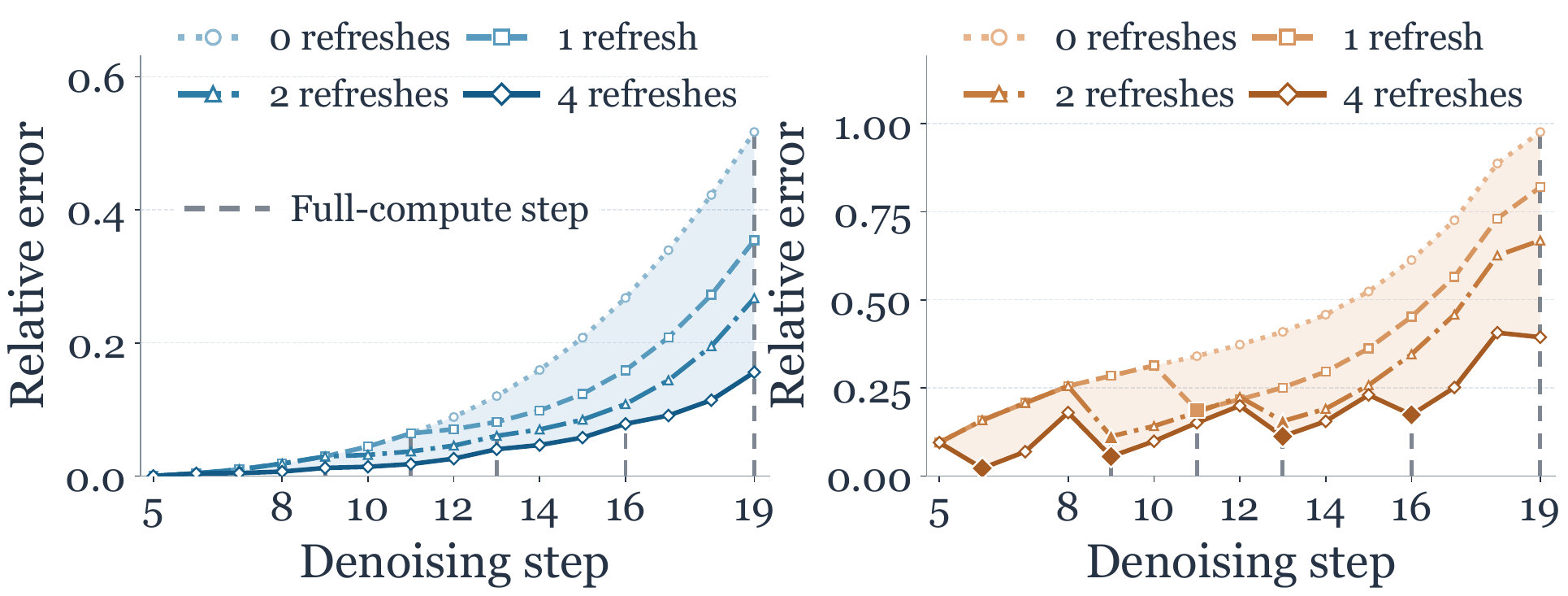}
    \caption{FLUX.1-dev}
    \label{fig:app-trajectory-refresh-flux}
  \end{subfigure}
  \caption{\textbf{Trajectory drift under intermediate full evaluations.}
    The left pair shows Wan and the right pair FLUX; each pair presents
    relative latent drift followed by velocity deviation.
    Dashed lines mark full evaluations; filled markers indicate
    extra refreshes. Shading spans the zero- and four-extra-refresh curves.
    All settings share full evaluations at steps $0$--$4$ and $19$.}
  \label{fig:app-trajectory-refresh}
\end{figure*}

We compare the resulting trajectories in Figure~\ref{fig:app-trajectory-refresh}. Relative to the setting with no extra refreshes, one, two, and four refreshes reduce latent error at the last denoiser input by $22.2\%$, $31.3\%$, and $52.2\%$ for Wan, and by $31.5\%$, $48.3\%$, and $69.8\%$ for FLUX. Meanwhile, the velocity deviation typically decreases at refresh steps. Consistent with the MiniMax-H3 observation, refreshes limit subsequent drift without resetting the latent state to the full-computation trajectory.

\section{Implementation Details}
\label{app:implementation}

We supplement Section~\ref{sec:method} with more implementation details. Execution costs and model-specific settings are described in Appendices~\ref{app:execution} and~\ref{app:backends}, respectively.

\subsection{Dynamic Refresh}
\label{app:refresh}

We evaluate the refresh discrepancy at 64 fixed, uniformly sampled visual-token positions, while fully computing the first block at every step.

\paragraph{Normalized reconstruction error.}
We use normalized reconstruction error to assess both magnitude and direction mismatches between the current update and its reconstruction from cached features. To make this explicit, consider the relative error $E_s=\|r_s-\widehat r_s\|_2/\|r_s\|_2$, setting aside the numerical denominator floor in Eq.~\eqref{eq:current-cache-defect}. For nonzero observations, let $q=\|\widehat r_s\|_2/\|r_s\|_2$ denote their norm ratio and $\phi$ their angle. Expanding the squared error gives
\begin{equation}
E_s^2=1+q^2-2q\cos\phi.
\label{eq:rms-geometry}
\end{equation}
The error therefore depends on both the norm ratio $q$ and the angular alignment $\cos\phi$. In implementation, the RMS denominator is bounded below by $10^{-8}$ to avoid division by nearly zero values.

\paragraph{Noise weighting.}
We weight the reconstruction discrepancy by the noise level to make refresh decisions sensitive to the denoising stage.
For the linear interpolation path $x_s=(1-\sigma_s)x_{\mathrm{clean}}+\sigma_s\epsilon$, the path velocity
is $\epsilon-x_{\mathrm{clean}}$. Given a velocity prediction
$\widehat v_s$, the clean-sample estimate and its response to a velocity perturbation at a fixed state are
\begin{equation}
\begin{aligned}
\widehat x_{\mathrm{clean}}&=x_s-\sigma_s\widehat v_s,\\
\delta\widehat x_{\mathrm{clean}}&=-\sigma_s\,\delta\widehat v_s.
\end{aligned}
\label{eq:flow-error-weight}
\end{equation}
This relation motivates weighting the discrepancy by $\sigma_s$ in
Eq.~\eqref{eq:dynamic-refresh}. The resulting first-block score is an
empirical control signal, not a bound on final generation error.
An opposite velocity convention changes the sign but preserves the
scaling factor; native time mappings are given in
Appendix~\ref{app:backends}.

\subsection{General Feature Gating}
\label{app:expensive-operations}

\paragraph{Selecting cache locations.}
During an initial full evaluation, we record operator inputs and outputs and trace their dependencies backward from the block outputs. When an eligible expensive result is reached, we select it for caching and stop tracing its input. Eligible operations include matrix multiplications, linear projections, and supported attention operations whose outputs contain at least $64$ times the block's input hidden width in elements.

\paragraph{Reconstruction with current conditioning.}
In the reuse steps, we substitute cached tensors at the selected locations and evaluate the remaining native operations $\mathcal S$ in Eq.~\eqref{eq:feature-gating-overview}. For a gated branch, the current gate acts on the cached feature before residual addition. We preserve native operation order and numerical types. Conditioning within the cached feature remains historical, as discussed in Section~\ref{sec:feature-gating}.

The recorded dependencies determine the cache locations for each block, including blocks with different residual branches or stream layouts. Structure recording and cache initialization occur within scheduled full steps. 

\subsection{Full-Cache Error Calibration}
\label{app:calibration}

\subsubsection{Fitting and Applying the Correction}

\paragraph{Channel-wise fit.}
We fit the observed error $U_s-C_a$ using the actual stored feature $C_a$. Flattening the non-channel dimensions gives $N$ row observations, including conditioning streams when present. We estimate one slope and one offset per channel by solving
\begin{equation}
\begin{aligned}
\min_{\beta,b}\quad
&\frac{1}{N}\left\|U_s-C_a-\beta\odot C_a-b\right\|_F^2\\
&\quad+\lambda\|\beta\|_2^2.
\end{aligned}
\label{eq:calibration-objective}
\end{equation}
Only the slope is regularized. The solution is
\begin{equation}
\begin{aligned}
\beta&=\frac{\operatorname{Cov}(C_a,U_s-C_a)}
{\operatorname{Var}(C_a)+\lambda},\\
b&=\operatorname{mean}(U_s-C_a)
-\beta\odot\operatorname{mean}(C_a).
\end{aligned}
\label{eq:cache-affine-fit}
\end{equation}
We compute moments independently for each channel over all $N$ rows,
using normalization by $N$; division is channel-wise.

\paragraph{Regularization scale.}
To account for feature-scale differences across cache tensors, we set
\begin{equation}
\lambda=\kappa\max\!\left(
\operatorname{mean}\!\left[\operatorname{Var}(C_a)\right],10^{-12}
\right).
\label{eq:cache-ridge-scale}
\end{equation}
Here, the mean is taken over channel variances, yielding one scalar
regularization strength per tensor. A constant channel has zero slope, with its mean error captured by the offset.

\paragraph{Cache update.}
We evaluate the fitted affine relation at $U_s$ and prepare $C_s$ using Eq.~\eqref{eq:calibrated-cache}. Calibration changes only the stored copy; the current native output remains unchanged. The prepared cache is held fixed until the next full refresh. The fit uses $C_a$, including any previous calibration, and applies independently to each eligible tensor and guidance branch.

\subsubsection{Joint Search of Calibration Parameters}
\label{app:calibration-search}

Following studying in Section~\ref{sec:para:eec}, we further jointly evaluate $\eta\in\{0.5,0.75,1\}$ and $\kappa\in\{0.01,0.03,0.1,0.3,1\}$ on MiniMax-H3, Wan2.1-T2V-1.3B, and HunyuanVideo. Within each model, prompts, seeds, native sampling settings, and refresh schedules are fixed across configurations.

We rank the configurations separately for PSNR, SSIM, and LPIPS within each model, assigning rank $1$ to the best result and average ranks to ties. Each rank is normalized as $(\mathrm{rank}-1)/14$, and the three normalized ranks are averaged to obtain a model-specific score. We select the configuration with the lowest worst-model score.

\begin{figure}[t]
    \centering
    \includegraphics[width=\linewidth]{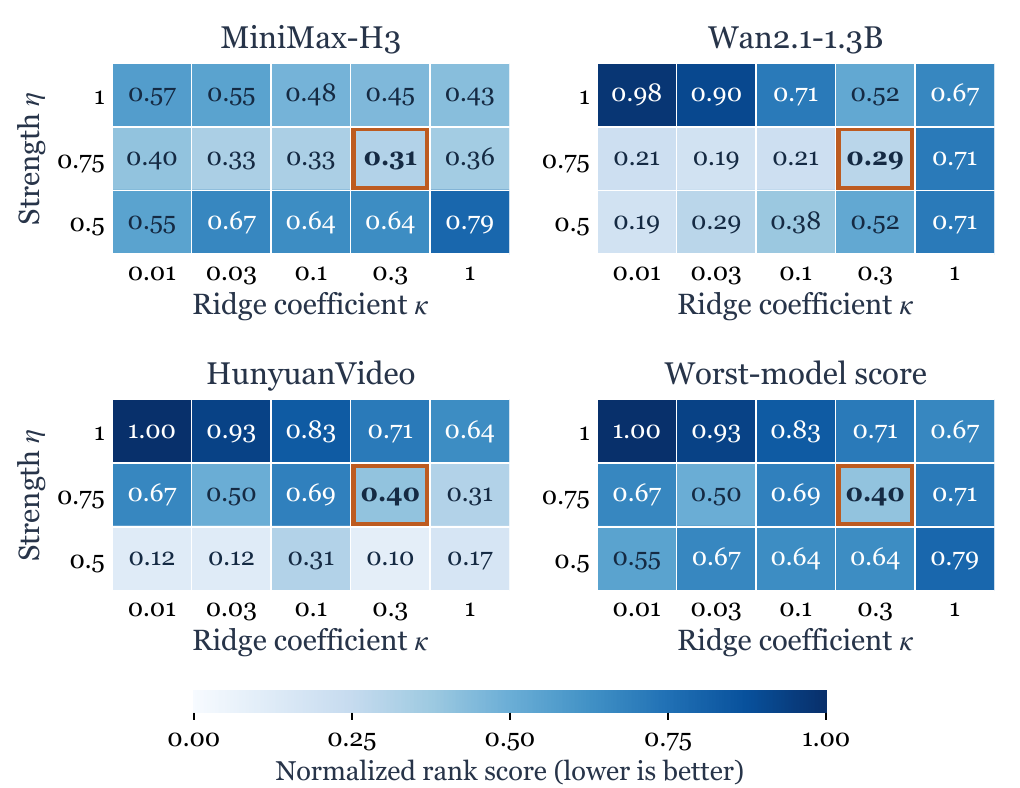}
    \caption{\textbf{Joint selection of calibration strength and regularization.} Normalized mean ranks for the three models and the worst-model score are plotted from left to right. Lower is better. Orange outlines mark $(\eta,\kappa)=(0.75,0.3)$. Scores reflect relative rankings within the tested grid.}
    \label{fig:eta-ridge-search}
\end{figure}

We compare the parameter configurations in Figure~\ref{fig:eta-ridge-search}. The shared choice under this criterion is $(\eta,\kappa)=(0.75,0.3)$. 



\section{Additional Main Experimental Results}
\label{app:additional-main-results}

\subsection{Text-to-Video Generation on HunyuanVideo}
\label{app:hunyuan-t2v}
We further evaluate DCA$^2$ on HunyuanVideo and report the results in Table~\ref{tab:hunyuan-text-to-video}.

\begin{table*}[t]
\centering
\caption{Quantitative comparison for \textbf{text-to-video} generation. We report available full-set results on VBench-2.0, using 20 requested sampling steps. \textbf{Bold} denotes the best performances, and \underline{underline} denotes the second-best performances.}
\label{tab:hunyuan-text-to-video}

\begin{adjustbox}{max width=\textwidth}
\begin{tabular}{@{}llcccccc@{}}
\toprule
\multirow{2}{*}{Model} &
\multirow{2}{*}{Method} &
\multicolumn{2}{c}{Efficiency} &
\multicolumn{4}{c}{Visual Quality} \\
\cmidrule(lr){3-4}
\cmidrule(lr){5-8}
& &
Latency (s)$\downarrow$ &
FLOPs (T)$\downarrow$ &
VBench-2.0$\uparrow$ &
PSNR$\uparrow$ &
SSIM$\uparrow$ &
LPIPS$\downarrow$ \\
\midrule

\multirow{7}{*}{HunyuanVideo}

& Base (20 steps)
& 222.63 (1.00$\times$) & 8903.87 (1.00$\times$) & 52.64\% & -- & -- & --
\\

& TeaCache ($\tau=0.4$)
& \textbf{89.92 (2.48$\times$)} & \textbf{3243.68 (2.74$\times$)} & \underline{49.63\%} & 20.12 & 0.7381 & 0.3265
\\

& TaylorSeer ($N=3$, $O=1$)
& \underline{91.95 (2.42$\times$)} & \underline{3285.53 (2.71$\times$)} & 49.49\% & 17.05 & 0.6845 & 0.4449
\\



& TC-Padé ($\tau=1.0$)
& 99.11 (2.25$\times$) & 3591.82 (2.48$\times$) & 48.93\% & \underline{25.78} & \underline{0.8426} & \underline{0.1780}
\\

& DBCache ($F_n=2$, $\tau=0.2$)
& 103.20 (2.16$\times$) & 3744.08 (2.38$\times$) & 49.47\% & 21.80 & 0.7896 & 0.2679
\\

\rowcolor{oursblue}
& DCA$^2$ (Ours, $\theta=0.1$)
& 121.25 (1.84$\times$)
& 4321.05 (2.06$\times$)
& \textbf{51.27\%}
& \textbf{27.41}
& \textbf{0.8832}
& \textbf{0.1340}
\\

\rowcolor{oursblue}
& DCA$^2$ (Ours, $\theta=0.2$)
& 99.30 (2.24$\times$)
& 3309.57 (2.69$\times$)
& 46.91\%
& 24.42
& 0.8204
& 0.2503
\\

\bottomrule
\end{tabular}
\end{adjustbox}

\end{table*}

\subsection{Text-to-Image Generation on DrawBench}
\label{app:drawbench}
We further evaluate FLUX.1-dev on DrawBench~\citep{saharia2022photorealistic} with $20$ sampling steps and report the results in Table~\ref{tab:text-to-image-drawbench}. 
\begin{table*}[t]
\centering
\caption{Text-to-image generation on DrawBench using FLUX.1-dev with 20 sampling steps. \textbf{Bold} denotes the best performances, and \underline{underline} denotes the second-best performances.}
\label{tab:text-to-image-drawbench}
\small
\setlength{\tabcolsep}{4pt}
\renewcommand{\arraystretch}{1.12}
\begin{adjustbox}{max width=\textwidth}
\begin{tabular}{@{}llccccccc@{}}
\toprule
\multirow{2}{*}{Model} & \multirow{2}{*}{Method} &
\multicolumn{2}{c}{Efficiency} &
\multicolumn{2}{c}{Image Quality} &
\multicolumn{3}{c}{Fidelity} \\
\cmidrule(lr){3-4} \cmidrule(lr){5-6} \cmidrule(lr){7-9}
& & Latency (s)$\downarrow$ & FLOPs (T)$\downarrow$ &
ImageReward$\uparrow$ & CLIP$\uparrow$ &
PSNR (dB)$\uparrow$ & SSIM$\uparrow$ & LPIPS$\downarrow$ \\
\midrule
\multirow{7}{*}{FLUX.1-dev}
& Base (20 steps)
& 11.71 (1.00$\times$) & 1487.69 (1.00$\times$)
& 0.9312 & \textbf{27.65}
& -- & -- & -- \\
& TeaCache ($\tau=0.6$)
& \underline{4.78 (2.45$\times$)} & \underline{591.56 (2.52$\times$)}
& 0.8258 & 27.32
& 19.23 & 0.7259 & 0.3340 \\
& TaylorSeer ($N=3$, $O=1$)
& 5.10 (2.30$\times$) & 595.35 (2.50$\times$)
& \textbf{0.9429} & 27.59
& 20.16 & 0.7625 & 0.2490 \\
& TC-Pad\'e ($\tau=1.0$)
& 5.22 (2.25$\times$) & 645.10 (2.31$\times$)
& 0.8212 & 27.63
& \underline{24.96} & 0.8131 & 0.2355 \\
& DBCache ($F_n=2, \tau=0.2$)
& 5.64 (2.08$\times$) & 698.35 (2.13$\times$)
& 0.8823 & 27.44
& 24.22 & \underline{0.8277} & \underline{0.2006} \\
\rowcolor{oursblue}
& DCA$^2$ (Ours, Slow, $\theta=0.1$, $\eta=0.75$)
& 5.92 (1.98$\times$) & 703.09 (2.12$\times$)
& \underline{0.8983} & \textbf{27.65}
& \textbf{24.98} & \textbf{0.8463} & \textbf{0.1636} \\
\rowcolor{oursblue}
& DCA$^2$ (Ours, Fast, $\theta=0.2$, $\eta=0.75$)
& \textbf{4.76 (2.46$\times$)} & \textbf{554.69 (2.68$\times$)}
& 0.7344 & \underline{27.64}
& 22.16 & 0.7406 & 0.3429 \\
\bottomrule
\end{tabular}
\end{adjustbox}
\end{table*}

\subsection{Audio Fidelity on MiniMax-H3}
\label{app:audio-fidelity}

We further complement the evaluation of MiniMax-H3 with audio fidelity, using the method configurations reported in Table~\ref{tab:text-to-video}. All settings use $20$ requested sampling steps.

We measure similarity between accelerated and full-computation audio using a frozen CLAP audio encoder, $f$. For each prompt--seed pair, let $a_i$ and $a_i^{\mathrm{base}}$ denote the accelerated and reference audio. We report
\begin{equation}
\mathrm{AudioSim}=\frac{1}{n}\sum_{i=1}^{n}
\cos\!\left(f(a_i),f(a_i^{\mathrm{base}})\right).
\label{eq:audio-similarity}
\end{equation}
We use the \texttt{laion/clap-htsat-unfused}~\citep{wu2023clap} checkpoint, average the stereo channels, and resample from $32$ to $48$\,kHz before applying the encoder's standard short-audio padding. Higher similarity indicates better preservation of audio content relative to Base.

\begin{table*}[t]
\centering
\caption{\textbf{Audio fidelity on MiniMax-H3.} 
\textbf{Bold} denotes the best performances, and \underline{underline} denotes the second-best performances.}
\label{tab:h3-audio-fidelity}
\small
\setlength{\tabcolsep}{5pt}
\begin{adjustbox}{max width=\textwidth}
\begin{tabular}{@{}lccccccc@{}}
\toprule
& Base & TeaCache & TaylorSeer & TC-Pad\'e & DBCache
& \multicolumn{2}{c}{DCA$^2$ (Ours)} \\
\cmidrule(lr){7-8}
& 20 steps & $\tau=0.4$ & $N=3$, $O=1$ & $\tau=1.0$
& $F_n=2$, $\tau=0.08$ & $\theta=0.1$ & $\theta=0.2$ \\
\midrule
Audio similarity $\uparrow$ & 1.0000 & \underline{0.8628} & 0.8311 & 0.7207 & 0.7410
& \textbf{0.9691} & 0.8532 \\
Speedup $\uparrow$ & $1.00\times$ & $1.83\times$ & $1.57\times$ & \underline{$1.88\times$}
& $1.86\times$ & $1.39\times$ & $\mathbf{1.94}\times$ \\
\bottomrule
\end{tabular}
\end{adjustbox}
\end{table*}

We report the audio fidelity results in Table~\ref{tab:h3-audio-fidelity}. Our quality setting ($\theta=0.1$) achieves the highest audio similarity among the accelerated methods.

\subsection{Calibration for Direct Cache Reuse}
\label{app:calibration-transfer}

To examine whether the benefit of calibration extends beyond our own cache design, we incorporate our correction into TeaCache, DBCache, and $\Delta$-DiT, which directly reuse cached computations. We evaluate these variants on Wan2.1-T2V-1.3B using VBench prompts and compare each original configuration with its calibrated counterpart. The variants add only our calibration to each baseline. PSNR, SSIM, and LPIPS measure fidelity to full-computation outputs, while generation time captures the added cost.

\begin{table*}[t]
\centering
\caption{\textbf{Calibration improves direct cache reuse.} Results on Wan2.1-T2V-1.3B with VBench prompts. \textbf{Bold} values indicate improved fidelity within each method pair.}
\label{tab:calibration-transfer}
\small
\setlength{\tabcolsep}{8pt}
\begin{adjustbox}{max width=\textwidth}
\begin{tabular}{@{}llrrrrr@{}}
\toprule
Method & Variant & PSNR $\uparrow$ & SSIM $\uparrow$ & LPIPS $\downarrow$
& Time (s) $\downarrow$ & Speedup $\uparrow$ \\
\midrule
\multirow{2}{*}{TeaCache ($\tau=0.4$)}
& Original & 16.2582 & 0.65775 & 0.43717 & 40.77 & $2.488\times$ \\
& \textbf{+ Direction Corrected} & \textbf{16.3638} & \textbf{0.65886} & \textbf{0.43087} & 42.46 & $2.389\times$ \\
\midrule
\multirow{2}{*}{DBCache ($F_n=2$, $\tau=0.2$)}
& Original & 29.1354 & 0.91597 & 0.07371 & 67.56 & $1.502\times$ \\
& \textbf{+ Direction Corrected} & \textbf{29.5697} & \textbf{0.93118} & \textbf{0.06971} & 68.41 & $1.483\times$ \\
\midrule
\multirow{2}{*}{$\Delta$-DiT ($N=2$)}
& Original & 15.7662 & 0.63659 & 0.43535 & 67.24 & $1.509\times$ \\
& \textbf{+ Direction Corrected} & \textbf{15.9118} & \textbf{0.63967} & \textbf{0.42567} & 68.63 & $1.478\times$ \\
\bottomrule
\end{tabular}
\end{adjustbox}
\end{table*}

We observe improvements in all three fidelity metrics for each corrected baseline (Table~\ref{tab:calibration-transfer}). DBCache exhibits the largest PSNR gain ($0.4343$\,dB), with SSIM increasing from $0.91597$ to $0.93118$ and LPIPS decreasing from $0.07371$ to $0.06971$. These results support the use of error calibration with the direct-reuse strategies, with a small additional runtime cost.

\subsection{Image-to-Video Generation on MiniMax-H3}
\label{app:h3-i2v}

To evaluate caching under image conditioning, we compare methods on MiniMax-H3 using VBench++ I2V~\citep{huang2025vbench++}. We generate $124$ frames at $832\times480$ resolution and $24$ fps, requesting $20$ sampling steps. We report the complete results in Tables~\ref{tab:h3-i2v} and~\ref{tab:h3-i2v-quality}. 

\begin{table*}[t]
\centering
\caption{\textbf{Quantitative comparison for Image conditioning generation on MiniMax-H3.} \textbf{Bold} denotes the best performances, and \underline{underline} denotes the second-best performances.}
\label{tab:h3-i2v}
\small
\setlength{\tabcolsep}{6pt}
\begin{adjustbox}{max width=\textwidth}
\begin{tabular}{@{}lrrrrr@{}}
\toprule
Method & Time (s) $\downarrow$ & Speedup $\uparrow$ & I2V Subject $\uparrow$ & I2V Background $\uparrow$ & Camera Motion $\uparrow$ \\
\midrule
Base (20 steps) & 140.75 & $1.00\times$ & 97.971 & 98.725 & 87.55 \\
\midrule
TeaCache ($\tau=0.4$) & 77.65 & $1.81\times$ & 97.959 & \underline{98.723} & \underline{87.92} \\
TaylorSeer ($N=3$, $O=1$) & 89.11 & $1.58\times$ & 97.914 & 98.661 & 87.87 \\
TC-Pad\'e ($\tau=1.0$) & \underline{73.31} & \underline{$1.92\times$} & 97.861 & 98.693 & \textbf{87.94} \\
DBCache ($F_n=2$, $\tau=0.08$) & 74.02 & $1.90\times$ & \underline{97.987} & 98.722 & 87.90 \\
\rowcolor{oursblue}
DCA$^2$ (Ours, $\theta=0.1$) & 103.11 & $1.37\times$ & \textbf{97.988} & \textbf{98.724} & \textbf{87.94} \\
\rowcolor{oursblue}
DCA$^2$ (Ours, $\theta=0.2$) & \textbf{72.65} & $\mathbf{1.94\times}$ & 97.211 & 97.994 & 87.81 \\
\bottomrule
\end{tabular}
\end{adjustbox}
\end{table*}

\begin{table*}[t]
\centering
\caption{\textbf{Video quality on MiniMax-H3.} Dynamic Degree measures the presence of motion and should be interpreted together with consistency and smoothness. \textbf{Bold} denotes the best performances, and \underline{underline} denotes the second-best performances.}
\label{tab:h3-i2v-quality}
\small
\setlength{\tabcolsep}{4pt}
\begin{adjustbox}{max width=\textwidth}
\begin{tabular}{@{}lrrrrrrr@{}}
\toprule
Method & \shortstack{Subject\\Consistency} & \shortstack{Background\\Consistency} & \shortstack{Aesthetic\\Quality} & \shortstack{Imaging\\Quality} & \shortstack{Temporal\\Flickering} & \shortstack{Motion\\Smoothness} & \shortstack{Dynamic\\Degree} \\
\midrule
Base (20 steps) & 95.16 & 97.30 & 61.41 & 69.77 & 98.27 & 99.20 & 48.78 \\
\midrule
TeaCache ($\tau=0.4$) & \underline{95.14} & \underline{97.46} & \textbf{61.48} & 69.81 & 98.34 & \underline{99.20} & \underline{47.97} \\
TaylorSeer ($N=3$, $O=1$) & 94.89 & 97.17 & 60.72 & \underline{70.37} & 98.25 & 99.18 & \textbf{48.37} \\
TC-Pad\'e ($\tau=1.0$) & 94.91 & 97.34 & 61.17 & 69.62 & \textbf{98.45} & \textbf{99.21} & 42.68 \\
DBCache ($F_n=2$, $\tau=0.08$) & \textbf{95.16} & 97.41 & \underline{61.44} & 69.65 & 98.34 & \underline{99.20} & 46.34 \\
DCA$^2$ (Ours, $\theta=0.1$) & \textbf{95.16} & \textbf{97.47} & \underline{61.44} & 69.86 & \underline{98.42} & \underline{99.20} & \underline{47.97} \\
DCA$^2$ (Ours, $\theta=0.2$) & 94.25 & 96.18 & 59.70 & \textbf{70.54} & 98.22 & 99.05 & 45.12 \\
\bottomrule
\end{tabular}
\end{adjustbox}
\end{table*}

Our quality setting ($\theta=0.1$) preserves scores close to full computation. Increasing the threshold to $\theta=0.2$ raises the speedup to $1.94\times$. These results demonstrate applicability to image-conditioned generation.

\section{Execution and Computational Cost}
\label{app:execution}

\paragraph{Execution schedule.}

We specify the mandatory full-evaluation steps and calibration schedule to complete the execution protocol. For \(T\) logical denoising steps, we fully evaluate steps $s\in\{0, 1, 2, 3, T-1\}$ and apply the dynamic refresh criterion at the remaining steps. Calibration begins at \(s=4\) when a compatible prior cache is available and is omitted at the final step.

\paragraph{Computational cost.}
For a cache tensor with $N$ rows and $D$ channels, calibration requires $O(ND)$ work at a full refresh. We accumulate centered moments over all rows in FP32 and write the adjusted cache in its native dtype. Temporary reduction buffers and the old/new cache pair coexist during fitting, without retaining a permanent second cache history. Reuse steps add no calibration computations or queries. Generation timing includes dependency tracing, cache transfers, calibration, text encoding, denoising, and decoding; model loading is reported separately.

\paragraph{FLOPs accounting.}
\label{app:flops-accounting}
We express the denoiser FLOPs cost as the sum of counted operator costs over all $C$ denoiser calls:
\begin{equation}
F_{\mathrm{dense}}=\sum_{j=1}^{C}\sum_{o\in\mathcal O_j}f(o),
\label{eq:dense-flops}
\end{equation}
where $\mathcal O_j$ is the set of operators included in the accounting at call $j$, and $f(o)$ is the FLOPs of operator $o$. We count each multiply-add as two operations, so multiplying an $m\times k$ matrix by a $k\times n$ matrix requires $2mkn$ FLOPs. For identical operator shapes across calls, this reduces to $F_{\mathrm{dense}}=C F_{\mathrm{forward}}$, where $F_{\mathrm{forward}}$ is the counted cost of one full denoiser evaluation. The FLUX accounting includes the attention matrix products $QK^\top$ and $AV$; the video estimates omit these quadratic self-attention terms.

\section{Backend Configuration}
\label{app:backends}

\paragraph{Models and sampling settings.}
We evaluate MiniMax-H3, Wan2.1-T2V-1.3B, and HunyuanVideo for video generation, FLUX.1-dev for image generation, and Qwen-Image-Edit for image editing. All main comparisons use $20$ requested sampling steps. We retain each model's native conditioning and sampling procedure and integrate caching into the Transformer block execution path.

For video generation, we use the Diffusers H3 pipeline, the official \texttt{wan.WanT2V} implementation, and the official \texttt{hyvideo} implementation. We summarize their output settings in Table~\ref{tab:video-inference-configuration}.

\begin{table}[!hbtp]
\centering
\small
\setlength{\tabcolsep}{4pt}
\begin{tabular}{lccc}
\toprule
Model & Resolution & Frames & Steps \\
\midrule
MiniMax-H3 & $832\times480$ & $124$ & $20$ \\
Wan2.1-T2V-1.3B & $832\times480$ & $81$ & $20$ \\
HunyuanVideo & $832\times480$ & $81$ & $20$ \\
\bottomrule
\end{tabular}
\caption{Video-generation settings for a $20$-step request.}
\label{tab:video-inference-configuration}
\end{table}

For FLUX.1-dev, we use the Diffusers \texttt{FluxPipeline} to generate $1024\times1024$ images with $20$ logical steps, guidance scale $3.5$, and maximum text length $512$. For Qwen-Image-Edit, we evaluate $20$-step image editing on the GEdit-CN and GEdit-EN splits, using the source images and corresponding editing instructions. The editing comparison uses the same threshold settings as the generation comparisons: $\theta=0.1$ and $0.2$ for the slow and fast settings.


\begin{table}[t]
\centering
\small
\setlength{\tabcolsep}{4pt}
\caption{Generation-backend configurations for a $20$-step request. Block indices are zero-based. Wan uses two guidance calls per logical step.}
\label{tab:backend-configuration}
\begin{adjustbox}{max width=\columnwidth}
\begin{tabular}{@{}lcccc@{}}
\toprule
Configuration & MiniMax-H3 & Wan2.1-T2V-1.3B & HunyuanVideo & FLUX.1-dev \\
\midrule
Blocks & $50$ & $30$ & $60$ & $57$ \\
Reusable indices & $1$--$48$ & $1$--$28$ & $1$--$58$ & $1$--$55$ \\
Denoise steps & $20$ & $20$ & $20$ & $20$ \\
Probe stream & Video & Video & Video & Image \\
\bottomrule
\end{tabular}
\end{adjustbox}
\end{table}

\paragraph{Cache layout.}
We use a fixed interval of interior blocks, leaving the first and final blocks fully evaluated. We list the cache layouts and call counts for the video and image generation backends in Table~\ref{tab:backend-configuration}. For FLUX and HunyuanVideo, indices follow native execution order, with dual-stream blocks preceding single-stream blocks.

\paragraph{Time coordinates and guidance.}
For MiniMax-H3, the native time coordinate increases from noise to clean data, giving $\sigma_s=1-t_s$. For Wan's UniPC scheduler and the HunyuanVideo flow scheduler, we use $\sigma_s=t_s/1000$; FLUX uses the scheduler's shifted sigma directly. These mappings follow native scheduler states, rather than the fraction of steps remaining. For Wan, the conditional branch determines the refresh schedule for both guidance branches, while caches and calibration fits are maintained separately.

\paragraph{Shared settings.}
As specified in Section~\ref{sec:experiments}, we use $\eta=0.75$ and $\kappa=0.3$ across models; their selection is described in Appendix~\ref{app:calibration-search}. The refresh probe uses $64$ visual tokens, while calibration uses all rows of each eligible cache tensor.

\section{Integration of DCA$^2$ with SGLang}
\label{sec:dca2_sglang}

\paragraph{Motivation.}
Our original DCA$^2$ formulation caches the attention and MLP activations of the
diffusion transformer at the block level. While effective on a single
high-memory GPU, this monolithic cache is poorly suited to practical
MiniMax-H3 deployment: keeping the full activation residual for all cached
blocks resident on every tensor-parallel rank consumes a large fraction of GPU
memory, on top of the already heavy H3 activations at high resolution and long
duration. This memory barrier effectively rules out low-card-count serving and
forces the model to be spread over more GPUs than necessary. To enable H3
deployment on fewer cards, we replace the monolithic cache with a
\emph{segmented residual cache} and compensate the resulting approximation with
a DCA$^2$ residual correction.

\paragraph{Segmented residual caching.}
Instead of caching attention/MLP tensors for every block, we partition the 48
transformer blocks into $N$ contiguous segments of equal size (each segment
therefore contains $48/N$ blocks) and cache, for every segment, its
\emph{aggregate residual}, i.e., the difference between the segment output and
its input. Each segment owns an independently quantized cache (INT8,
group size 128) and an independent risk scheduler. At every denoising step, a
segment whose predicted risk is below a threshold is skipped entirely: the
cached residual is injected at the segment boundary, while all remaining blocks
of that segment are bypassed. Segments whose risk exceeds the threshold are
recomputed. Because each cached unit is now a much smaller tensor
($48/N$ blocks instead of the whole backbone), the cache is allocated,
quantized, and refreshed in bounded chunks, and the reuse or refresh decisions are
made at a granularity that matches the available memory budget, and we can deploy MiniMax H3 with only two GPUs per replica while serving four
replicas in parallel on a single node.

\paragraph{DCA$^2$ residual correction.}
Aggregating several blocks into one cached residual introduces a systematic
approximation error, because the stale segment residual no longer matches the
drifting input at reuse time. We therefore apply a DCA$^2$-style affine ridge
calibration at every refresh. Flattening the new residual over all token rows,
we fit a per-channel affine map $\Delta \approx \beta \odot x + b$ from the
previously cached residual $x$ to its change $\Delta = y - x$, where
$\beta = \mathrm{cov}(x,\Delta)/(\mathrm{var}(x)+\lambda)$ with
$\lambda = 0.3\,\overline{\mathrm{var}(x)}$ and
$b = \mathbb{E}[\Delta] - \beta \odot \mathbb{E}[x]$. The new residual is then
corrected as
\begin{equation}
  y' = y +\eta\,(\beta \odot y + b), \qquad \eta = 0.75,
\end{equation}
and $y'$, rather than $y$, is quantized into the segment cache. The moments are
accumulated in a chunked manner over token rows and all-reduced across
tensor-parallel ranks, so the calibration is exact under TP and incurs
negligible extra memory.

\paragraph{Reuse policy and engineering integration.}
For each segment and step, the scheduler estimates a motion signal from the
input drift and the AdaLN gate drift and predicts the risk as
$(\varepsilon_q + \rho \cdot d)/\mathrm{ref}$, where $\varepsilon_q$ is the
quantization error of the cached residual, $d$ the clock distance since the
last refresh, $\rho$ the estimated error growth rate, and $\mathrm{ref}$ the
median calibration error observed during warm-up. A segment is reused when its
predicted risk is below $\theta = 3.0$, subject to a 5-step warm-up, a
final-step guard, and a continuous-reuse guard of at most 3 steps. The whole
mechanism is implemented as a lightweight patch to the SGLang MiniMax-H3
pipeline: each block's forward is wrapped, the exact segment-boundary input is
retained, cached residuals are injected at segment starts, and the remaining
blocks are bypassed. No model weights or CUDA kernels are modified, and the
residual paths reuse the existing group-wise INT8 codec, so the integration is
transparent to the serving stack and composes with the standard SGLang
request API.

\paragraph{Deployment setting and results.}
We evaluate the integrated system on a VBench subset (61 prompts, FL2VA, 20
steps, 5\,s, 768p, 16:9) with four replicas $\times$ two GPUs
(TP$=$2, Ulysses$=$1) on a single 8$\times$RTX~6000D node. Table~\ref{tab:segmented-caching}
reports quality and speedup for DCA$^2$ with different segment counts
($N$), against the dense baseline and the Cache-DiT baseline. With DCA$^2$ ($N=1$ )
degenerates to a single range cached residual and achieves $1.84\times$
speedup with only a $0.4\%$ VBench drop; $N=2$ maximizes throughput
($1.89\times$) at a $2.3\%$ VBench drop, while $N=4$ provides the best
quality-speed balance among the multi-segment variants. All variants remain
within $2.3\%$ of the dense VBench score, and the residual correction is
essential for keeping the semantic dimensions (e.g., object class and human
action) close to dense after segmentation.

\definecolor{oursblue}{RGB}{235,244,255}

\begin{table*}[!hbtp]
\centering
\caption{Quantitative comparison for \textbf{segmented caching integration} on
MiniMax-H3 (FL2VA, 20 steps, 5\,s, 768p).
Latency is measured with four replicas $\times$ two GPUs
(TP$=$2, Ulysses$=$1); speedup is relative to Base and reported in
parentheses. \textbf{Bold} denotes the best performances, and
\underline{underline} denotes the second-best performances.}
\label{tab:segmented-caching}

\begin{adjustbox}{max width=\textwidth}
\begin{tabular}{@{}llcccccc@{}}
\toprule
\multirow{2}{*}{Model} &
\multirow{2}{*}{Method} &
\multicolumn{2}{c}{Efficiency} &
\multicolumn{3}{c}{Visual Quality} \\
\cmidrule(lr){3-4}
\cmidrule(lr){5-7}
& &
Latency (s)$\downarrow$ &
VBench-2.0$ \uparrow$ &
PSNR$\uparrow$ &
SSIM$\uparrow$ &
LPIPS$\downarrow$ \\
\midrule

\multirow{6}{*}{MiniMax-H3}

& Base (20 steps)
& 260.0 (1.00$\times$)
& \textbf{80.97\%}
& --
& --
& --

\\

& Cache-DiT ($F_n=2$, $\tau=0.05$)
& 184.3 (1.41$\times$)
& 80.53\%
& \underline{24.18}
& \underline{0.8298}
& \underline{0.1544}
\\

& \textbf{DCA$^2$ (Ours, $N=1$)}
& 141.6 (1.84$\times$)
& \underline{80.64\%}
& \textbf{24.62}
& \textbf{0.8421}
& \textbf{0.1449}
\\

& \textbf{DCA$^2$ (Ours, $N=2$)}
& \textbf{137.5 (1.89$\times$)}
& 79.09\%
& 23.88
& 0.8270
& 0.1741
\\

& \textbf{DCA$^2$ (Ours, $N=4$)}
& \underline{138.1 (1.88$\times$)}
& 80.46\%
& 23.99
& 0.8306
& 0.1649
\\

& \textbf{DCA$^2$ (Ours, $N=8$)}
& 140.5 (1.85$\times$)
& 79.51\%
& 23.74
& 0.8274
& 0.1709
\\

\bottomrule
\end{tabular}
\end{adjustbox}
\end{table*}

\subsection{Qualitative Case Studies}
\label{sec:case-study}

\begin{figure*}[!hbtp]
    \centering
    \includegraphics[width=\textwidth, trim=90 195 50 152, clip]{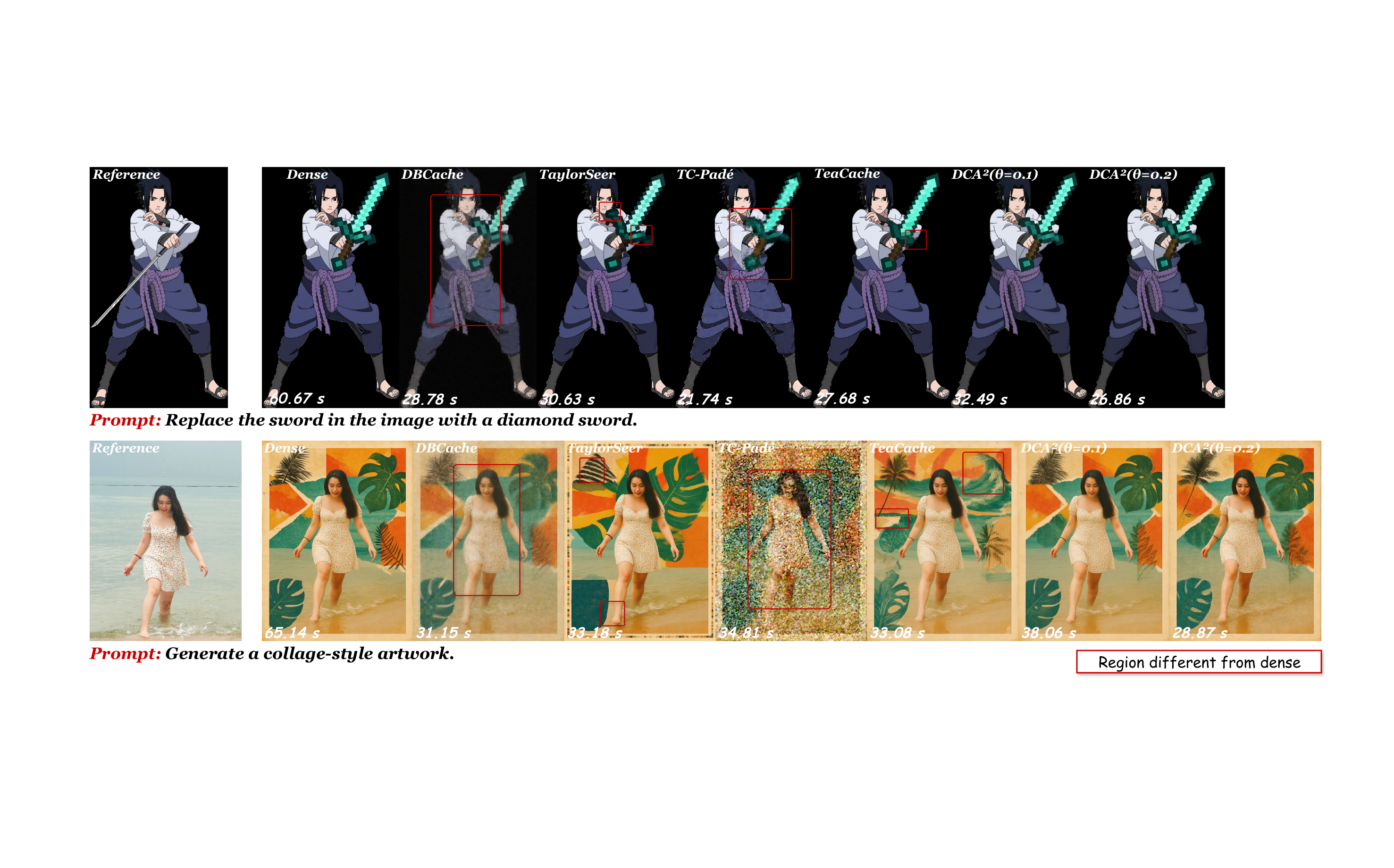}
    \caption{Qualitative comparison on image editing using
    Qwen-Image-Edit. The two rows show localized object replacement
    and global style transformation, respectively. The reference
    images are provided in the leftmost column, and generation
    latency is reported for each method. Red boxes highlight
    selected regions with visible differences from the dense output.}
    \label{fig:edit-case}
\end{figure*}

\begin{figure*}[!hbtp]
    \centering
    \includegraphics[width=1\linewidth, trim = 30 50 30 52, clip]{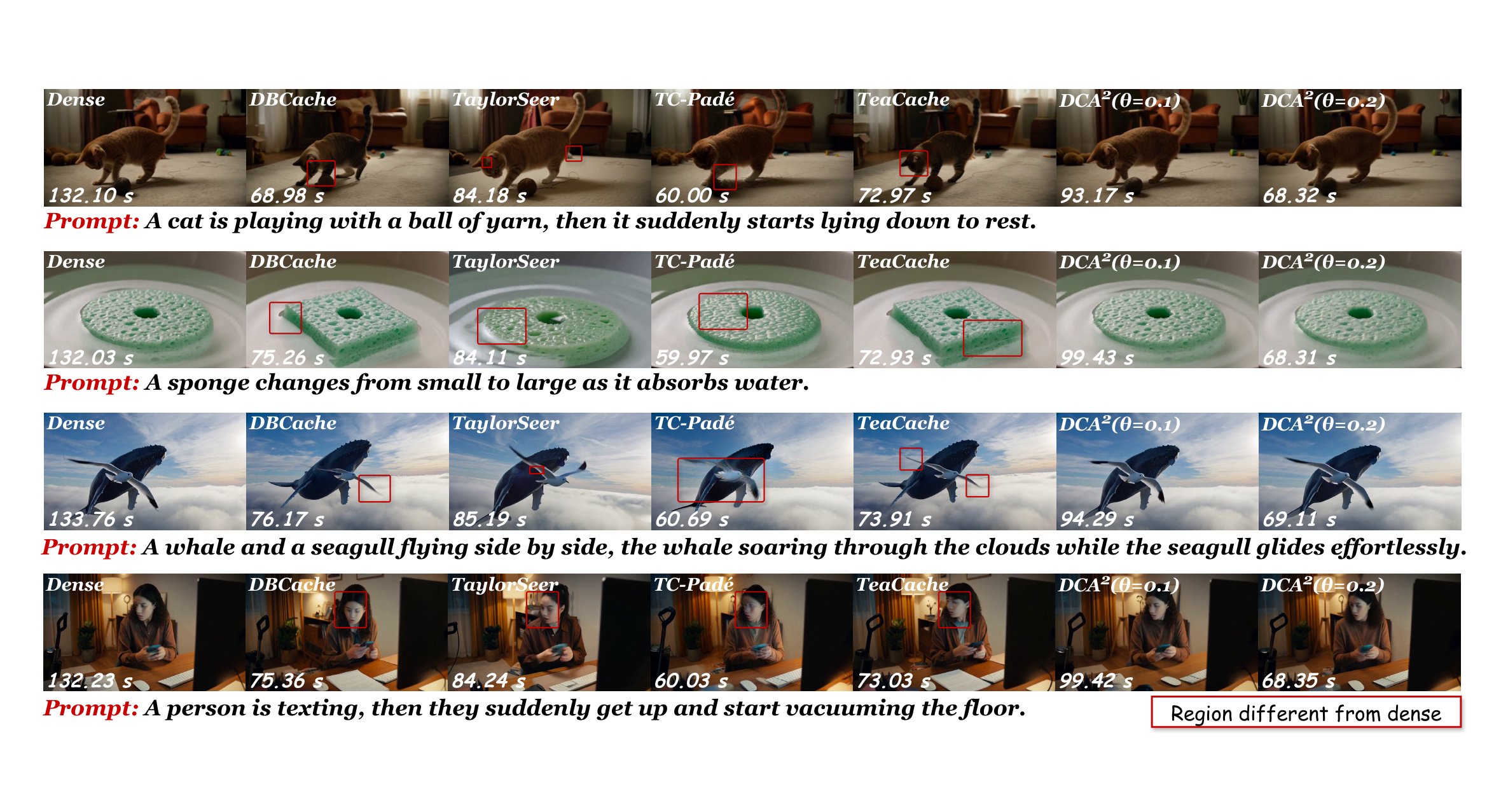}
    \caption{Qualitative comparison on MiniMax-H3. Each row corresponds to
    one prompt, and the columns show the dense reference, DBCache,
    TaylorSeer, TC-Pad\'e, TeaCache, and DCA$^2$ with
    $\theta\in\{0.1,0.2\}$. The reported latency is shown in each result.
    Red boxes highlight regions with visible deviations from the dense
    reference.}
    \label{fig:minimax-case}
\end{figure*}

\begin{figure*}[!hbtp]
    \centering
    \includegraphics[width=1\linewidth, trim=30 45 30 22, clip]{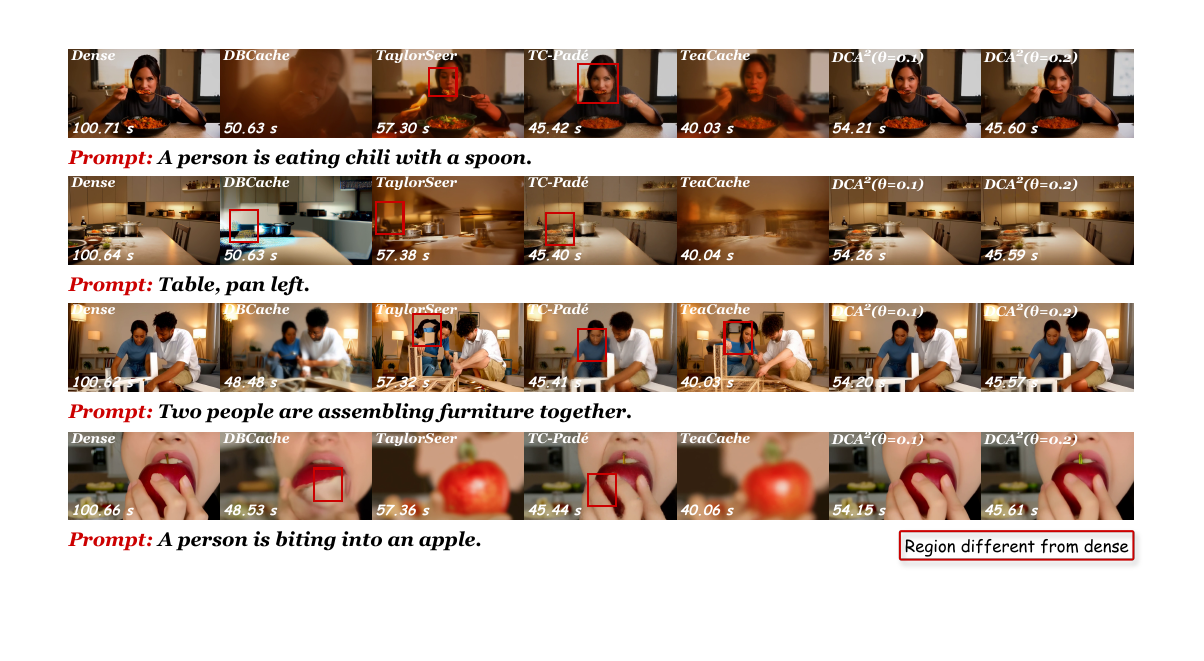}
    \caption{Qualitative comparison on Wan2.1-T2V-1.3B. The four rows cover object
    interaction, camera motion, multi-person activity, and fine-grained
    object interaction. DCA$^2$ preserves the scene semantics and local
    structures while reducing the generation latency. Red boxes indicate
    regions that differ from the dense result.}
    \label{fig:wan-case}
\end{figure*}

We present qualitative comparisons on MiniMax-H3, Wan2.1-T2V-1.3B, and
Qwen-Image-Edit, covering video/image generation and image editing.
The examples illustrate how different acceleration methods affect
object structure, fine-grained appearance, and editing fidelity,
alongside their generation latency.

\paragraph{MiniMax-H3.}
Figure~\ref{fig:minimax-case} presents four representative examples on
MiniMax-H3, including object motion, deformation, interaction, and
appearance preservation. The dense model maintains the intended temporal
semantics, such as the cat transitioning from playing to resting, the
sponge expanding after absorbing water, and the whale and seagull flying
together. In contrast, aggressive approximation methods may introduce
noticeable local changes, including object deformation, blurred structures,
and inconsistent motion. DBCache and TaylorSeer produce visible deviations
in several highlighted regions, while TC-Pad\'e achieves lower latency at
the cost of substantial visual degradation. TeaCache preserves the global
scene structure but still exhibits local inconsistencies.

DCA$^2$ provides a more favorable quality-efficiency trade-off. In
particular, the slow configuration with $\theta=0.1$ remains visually close
to the dense reference across all four cases. The fast configuration with
$\theta=0.2$ further reduces latency while preserving the main objects,
scene layout, and motion semantics. This suggests that directional
calibration can effectively compensate for the trajectory drift caused by
residual reuse.

\paragraph{Wan2.1-T2V-1.3B.}
Figure~\ref{fig:wan-case} shows four examples generated with Wan2.1-T2V-1.3B. The cases
cover human-object interaction, camera motion, multi-person activity, and
fine-grained object interaction. The baseline methods often suffer from
over-smoothing, incorrect local structures, or changes in object appearance,
as shown by the highlighted regions. These errors are particularly visible
in the chili-eating, table-panning, and apple-biting examples.

Both DCA$^2$ configurations retain the overall composition and semantic
actions of the dense outputs. The slow configuration produces results that
are nearly indistinguishable from the dense reference, while the fast
configuration maintains comparable visual structure at substantially lower
latency. Overall, the two case studies demonstrate that DCA$^2$ is able to
reuse intermediate residuals while correcting their directional error,
leading to stable generation quality across different video diffusion
models and motion patterns.

\paragraph{Image Editing.}
Figure~\ref{fig:edit-case} extends the qualitative comparison to
Qwen-Image-Edit, covering both localized object replacement and global
style transformation. In the sword-replacement example, the desired edit
requires introducing a diamond sword while preserving the character's
appearance, pose, and clothing. DBCache and TC-Pad\'e introduce visible
distortions around the character and the edited object, while TaylorSeer
and TeaCache exhibit more localized differences in the sword and nearby
regions. Both DCA$^2$ configurations produce a recognizable diamond sword
and preserve the character structure, closely resembling the dense output.

The collage-style example requires a broader transformation of the image
while retaining the subject and scene composition. DBCache produces a
noticeably blurred result, and TC-Pad\'e exhibits substantial noise.
TaylorSeer and TeaCache retain the main subject but introduce differences
in the decorative patterns and background layout. In comparison,
DCA$^2$ preserves the subject's appearance and produces collage textures
and scene arrangements that are visually close to the dense reference.
Across these two examples, the fast configuration reduces latency from
60.67\,s to 26.86\,s and from 65.14\,s to 28.87\,s, respectively,
corresponding to approximately $2.26\times$ speedup in both cases.
These examples complement the video comparisons by showing that the
proposed calibrated residual reuse is also applicable to image editing,
including both local and global modifications.

\section{Limitations}

Although DCA$^2$ improves the reliability of cached residual reuse through
error calibration, several limitations remain.
Our calibration mechanism is training-free and estimates the correction
using ridge regression at refresh steps. This lightweight formulation
captures only part of the relationship between the observed features and
the residual approximation error. Consequently, it may not fully correct
nonlinear or rapidly changing deviations, particularly when cached
residuals are reused over longer intervals. A promising direction is to
learn a lightweight, state-conditioned error predictor that captures
richer correction patterns while retaining the efficiency benefits of
caching.

In addition, our reuse decisions depend on a threshold that controls the
quality-efficiency trade-off. A fixed threshold may not be optimal across
different inputs, models, and stages of denoising. Future work could
investigate uncertainty-aware scheduling that jointly determines when
to refresh the cache and how strongly to apply calibration, adapting
the computation budget to the current generation state.

Finally, DCA$^2$ primarily reduces denoiser computation, while text
encoding, modality-specific processing, decoding, and cache management
remain sources of latency and memory consumption. Its end-to-end
speedup therefore depends on the workload and deployment configuration.
Combining calibrated reuse with complementary techniques, such as
attention optimization, cache compression, and reduced-step sampling,
is a useful direction toward further acceleration.

\end{document}